\documentclass[10pt,twocolumn]{article}
\usepackage[T1]{fontenc}
\ifdefined\XeTeXversion\else\usepackage[utf8]{inputenc}\fi
\usepackage{amsmath,amssymb,booktabs,array,graphicx,xcolor,multirow}
\usepackage{xurl}
\usepackage{microtype}
\usepackage[hidelinks,hypertexnames=false]{hyperref}
\usepackage{preprint}
\preprinttitleheader{Beyond Routing Flips \quad $\cdot$ \quad Numerical Mismatch in MoE Reinforcement Learning}
\hypersetup{pdfauthor={Zhiyuan Zhang},pdftitle={Beyond Routing Flips: How Numerical Mismatch Changes Learning Signals in Mixture-of-Experts Reinforcement Learning}}
\newcommand{\detd}{\texttt{det}}
\newcommand{\logd}{\texttt{log}}
\newcommand{\ind}{\mathbf{1}}
\newcommand{\norm}[1]{\lVert #1\rVert_2}
\newcommand{\PNo}{D_{\mathrm{PN}}}
\newcommand{\qedp}{\hfill\rule{.58em}{.58em}}

\makeatletter
\let\tableinput\@@input
\makeatother
\begin{document}
\twocolumn[
\preprinttitleblock{Beyond Routing Flips: How Numerical Mismatch Changes Learning Signals\\in Mixture-of-Experts Reinforcement Learning}{\textbf{Zhiyuan Zhang} \quad$\cdot$\quad University of Hertfordshire \quad$\cdot$\quad \texttt{zhiyuanzhang912@gmail.com}\\[3pt]\textit{Preprint, version 3 \quad$\cdot$\quad 15 December 2026}}
]
\begin{abstract}
In a mixture-of-experts language model, the way one response is routed can determine whether a token in another response contributes directly to the policy gradient. We study this effect in OLMoE trained with group relative policy optimization. Across 300 recorded batches, clipping suppressed the direct gradient at 15,911 token positions. At 4,741 of these positions, the sampler and trainer selected the same expert set in every layer. Replaying the sampled routes along each target prefix left 309 positions clipped. Extending replay to all eight responses in each microbatch raised the count to 312, yet 273 positions changed status. We traced all four disagreements at the initial checkpoint. With the ordered routes of the target prefix fixed, reassigning zero-valued rows from other responses to different experts switched clipping in both directions. In 12 separate paired updates with the training forward pass held fixed, changing the denominator of the policy ratio produced gradient differences of 27.56\% to 58.98\% of the detached baseline norm before global clipping. Aggregate routing and clipping counts can therefore hide changes in the learning signal. Fifteen online runs with three seeds per condition leave the effect on held-out accuracy unresolved.
\end{abstract}
\section{Introduction and Research Questions}
\label{sec:intro}
Consider a model learning from eight answers to one arithmetic question. One answer earns an above-average reward. For its 25th generated token the trainer assigns 1.087 times the sampled probability when it replays the experts used along that answer's prefix. Both passes process the same eight responses. Extending the route override to all eight raises the ratio to 1.241. The focal prefix takes the same ordered experts at every layer. The first ratio produces a nonzero derivative of the policy loss. The second crosses the clipping threshold of 1.2 and removes that derivative.

Why can the other answers matter? Causal attention never reads their content. A grouped expert kernel can still process rows from all eight answers together. Changes in the rows assigned to an expert can change how the kernel evaluates a dot product. A discrepancy at an earlier position can then reach the target through attention. This explanation makes a testable prediction. If the other rows matter through their grouping, their assignments alone should sometimes suffice to exchange the decisions, even after replacing their values with zeros.

We test that prediction in the example above (Case A, training question 6615) and three further cases. We then ask what can be inferred about learning from the resulting changes in local derivatives. This requires more than counting clipped tokens. A derivative that remains active can change magnitude. Several derivatives can reinforce or cancel in a shared parameter. Finally, an optimizer can attenuate a gradient difference while placing two updated weights on opposite sides of a rounding threshold.

\begin{figure*}[t]
\centering
\includegraphics[width=\textwidth]{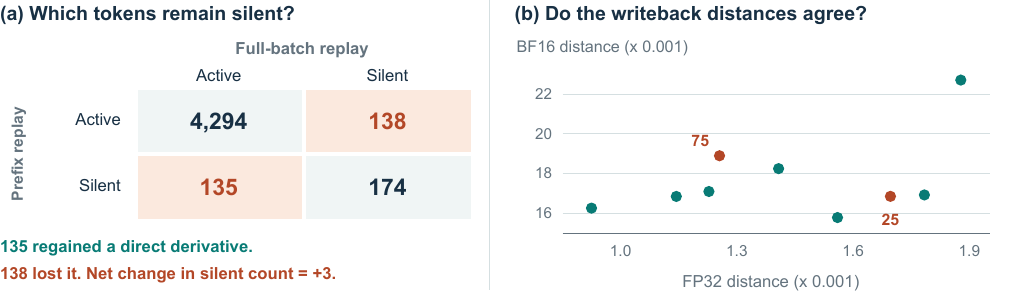}
\caption{\textbf{Two paired comparisons expose the limits of aggregate diagnostics.} (a) The same 4,741 originally silent targets under isolated-prefix and full-batch replay. Off-diagonal counts measure changes of membership. (b) Each point compares two denominators at one of nine noninitial training states. The two labeled points mark steps 25 and 75 of seed 1. The smaller FP32 discrepancy accompanies a larger BF16 discrepancy. The panels use different batches and interventions.}
\label{fig:teaser}
\end{figure*}

\paragraph{Prior evidence and the question that remains.}
\citet{vexact} used a zero-mismatch reference to identify direct optimization effects of training--inference mismatch. \citet{parkclip} established an entropy bias from asymmetric clipping. Routing replay \citep{replay} fixes discrete choices, and Sampler Replay \citep{sampler26} uses richer information to approximate the sampler's gradient.
Our contribution is a set of controlled comparisons that determine when agreement on one measured quantity still permits a different outcome at the next operation. We organize them around four questions.

\paragraph{RQ1. Do matched routes preserve a token's direct derivative?}
We compare three replay scopes on the same targets. At the initial checkpoint we exchange peer assignments in both directions, with the focal routes and the reward fixed (\S\ref{sec:routes}).

\paragraph{RQ2. Which sign loses more signal?}
We derive an exact condition using both tails of the probability ratio. We test it on fixed trajectories and examine why a model fitted to the first two moments can predict the wrong sign (\S\ref{sec:signals}).

\paragraph{RQ3. Does a change in the loss predict the update?}
We isolate the effect of zeroing derivatives on a shared backward graph. Separate paired updates measure the dependence on history and rounding (\S\S\ref{sec:updates}--\ref{sec:adamw}).

\paragraph{RQ4. What remains visible after online training?}
We compare policies that generate their own answers. The sampling units are training runs. A local intervention supplies no extra replicate for the accuracy comparison (\S\ref{sec:campaign}).

Figure~\ref{fig:teaser} illustrates the distinction. The first panel tests the same targets under two replay scopes. The second tests the same two denominator rules at different training states. Joining these studies into a single causal account of an accuracy difference would require further measurements on the same examples.

\section{Background}
\label{sec:background}
\subsection{Floating-point execution and sparse experts}
A sampler extends a sequence using cached keys and values. A trainer can score all positions in the completed sequence in parallel. Even with a causal mask, the two executions may use different matrix shapes, reduction orders or intermediate precision. For round-to-nearest binary32, adding $1$ to $2^{24}$ rounds to $2^{24}$. Thus the computed sum of $2^{24},1,-2^{24}$ can be zero or one depending on which two terms are added first. A bitwise check asks whether two executions returned identical words. Accuracy asks how close a result is to a specified numerical reference. Two paths can agree on the same approximation.

At position $i$ in a mixture-of-experts (MoE) layer, let $h_i$ be the hidden state, $E_i$ the top-$k$ indices of the router logits, and $p_{ie}$ the softmax weight for expert $e$. The expert contribution in the model studied here is
\[
       z_i=\sum_{e\in E_i} p_{ie} f_e(h_i).
\]
The softmax covers all experts and the selected weights are left unnormalized. A small perturbation can swap the experts ranked $k$ and $k+1$. We call a change in the unordered set a \emph{set flip} and record changes of order separately. Equal ordered IDs leave $h_i$, the gate weights and the arithmetic used by $f_e$ unconstrained. In particular, a second response can change the number and order of rows in the same expert's matrix without supplying any attention keys to the first response.

\subsection{Separating execution from policy change}
For the same action and context, write $\ell_s(\theta)$ for its sampled log probability and $\ell_t(\theta)$ for the trainer's value. For two weight versions $\theta,\theta'$,
\begin{equation}
\begin{aligned}
  \ell_t(\theta')-\ell_s(\theta)
    &=\underbrace{\ell_t(\theta)-\ell_s(\theta)}_{\text{same-version gap }\delta}\\
    &\quad+\underbrace{\ell_t(\theta')-\ell_t(\theta)}_{\text{change on trainer path}} .
\end{aligned}\label{eq:decomp}
\end{equation}
A stale probability, a stored value rounded during logging, and a numerical discrepancy at fixed weights have different interpretations. We use one update per freshly sampled batch, retain FP32 log probabilities, and compare the two forward paths before that update. An arm with injected noise additionally includes the realized sampling perturbation in $\delta$.

\subsection{From a group reward to a signed derivative}
For each question we sample eight responses. With binary reward $R_j$, GRPO standardizes within the group and assigns every generated token $i$ of response $j$ the advantage
\[
 A_i=(R_j-\bar R)/(\sigma_R+10^{-6}),
\]
where $\sigma_R$ is the population standard deviation \citep{deepseekmath,mroueh}. An all-correct or all-incorrect group gives zero advantages. Let $N$ count all valid response positions, including end-of-sequence tokens and positions with zero advantage. The clipped policy loss \citep{ppo} in this implementation is
\begin{equation}
\begin{aligned}
  L&=-\frac1N\sum_i A_i f_i(r_i),\quad
  r_i=\exp(\ell_{t,i}-\ell_{\mathrm{old},i}),\\
  f_i(r)&=\begin{cases}
    \min(r,u), & A_i\ge0,\\
    \max(r,l), & A_i<0,
  \end{cases}
\end{aligned}\label{eq:loss}
\end{equation}
with $l=0.8$ and $u=1.2$. The sum runs over valid positions. We apply no KL penalty.

\paragraph{Detached trainer (\detd).}
Use $\ell_{\mathrm{old},i}=\operatorname{stopgrad}(\ell_{t,i})$. This makes $r_i=1$ in the forward calculation, while $\partial r_i/\partial\ell_{t,i}=1$. This gives a trainer-side reference derivative on the observed data. It does not evaluate the sampler's Jacobian.

\paragraph{Logged sampler (\logd).}
Use the fixed recorded $\ell_{s,i}$, so that $r_i=\exp(\delta_i)$. The same-version gap can now influence both the strength and the presence of a direct derivative. With the opposite sign of advantage the same ratio can have a different effect.

\paragraph{Clipping and threshold ties.}
For finite positive ratios away from the relevant kink, define
\begin{equation}
 b_i=\frac{\partial L}{\partial\ell_{t,i}}
 =-\frac{A_i}{N}
 \begin{cases}r_i\ind\{r_i<u\},&A_i>0,\\
 r_i\ind\{r_i>l\},&A_i<0,\\
 0,&A_i=0.
 \end{cases}\label{eq:b}
\end{equation}
The real-valued objective is continuous and has no unique derivative at its active kink. The elementwise minimum and maximum used for online training split the derivative equally at a tie, giving $-A_i r_i/(2N)$ there. We compare against the bounds in the arithmetic used for the ratio. We call a nonzero-advantage position \emph{silent} when clipping sets $b_i$ to zero. A negative-advantage token with $r_i>1.2$ remains active. A two-sided out-of-band count would misclassify it.

\subsection{What a token contributes}
On a fixed differentiable graph with fixed discrete selections, let $J_i=\nabla_\theta\ell_{t,i}$. In exact arithmetic,
\begin{equation}
      g=\nabla_\theta L=\sum_i b_i J_i.
      \label{eq:gradient}
\end{equation}
A silent token has no direct term here. Its context can still influence other losses through attention. Even equal $b_i$ arrays do not imply equal parameter gradients if two executions have different $J_i$. Section~\ref{sec:updates} tests the linear prediction on a shared graph, where finite-precision reductions can violate exact superposition.

\section{Controlled Experimental Framework}
\label{sec:reference}
\subsection{Common model and training procedure}
The online model is OLMoE-1B-7B-0125-DPO \citep{olmoe,olmoedpo}. Each of its 16 layers selects eight of 64 experts. We update the query, key, value and output projections of attention and the router in each layer, giving 80 tensors with 270,532,608 trainable coordinates. Expert parameters remain frozen. Gradients still propagate through expert operations to the trainable weights. This restriction limits what our results imply for end-to-end expert adaptation.

From 7,473 RLVR-GSM training items \citep{rlvrgsm}, a fixed shuffle assigns 7,000 to the main pool and the remaining 473 to preliminary work. Each seed supplies 1,600 main questions without replacement. Each update uses 16 questions, with the eight answers to each question forming one microbatch. Sampling uses a zero-shot prompt, temperature one, no truncation of the vocabulary and a cap of 320 generated tokens. A completed answer earns one if its last number matches the ground truth within $10^{-6}$. Missing numbers and responses truncated before EOS earn zero. Keyed Gumbel randomness and question order are shared across arms within a seed. Shared randomness cannot keep the answers identical after the policies diverge.

Each microbatch produces BF16 gradients that accumulate in order into FP32 master gradients. We clip the global norm at one and use fused AdamW \citep{adamw} with learning rate $2\cdot10^{-6}$, $(\beta_1,\beta_2)=(0.9,0.999)$, stabilizer $10^{-8}$ and zero weight decay. FP32 master weights round to BF16 for the next forward pass. We index batches from zero. A fork at step 50 uses the state after 50 completed updates and normally applies bias correction for update 51.

\begin{table*}[t]
\centering\small
\caption{\textbf{Which comparisons share observations?} The first five rows use fixed inputs or recorded states. The final row permits the policies to collect different data. The entropy and gradient analyses reuse historical runs.}
\label{tab:design}
\begin{tabular}{@{}>{\raggedright\arraybackslash}p{.235\textwidth}>{\raggedright\arraybackslash}p{.277\textwidth}>{\raggedright\arraybackslash}p{.205\textwidth}>{\raggedright\arraybackslash}p{.205\textwidth}@{}}
\toprule
Unit & Held fixed & Changed & Readout\\
\midrule
300 A0 logged batches & Weights, responses, old log probabilities, rewards & Scope of assigned expert IDs & Silence at matched targets and across the batch\\[2pt]
Four disagreements and four controls & Initial weights, focal prefix IDs, zero peer inputs & Assignments of placeholder rows & Trace, probability ratio and derivative\\[2pt]
1,200 recorded A0/A7 batches & Each trajectory's valid tokens, advantages, entropy & Denominator or clip bounds & Coefficient mass by sign\\[2pt]
One separate pilot batch & Forward graph, 27,051 positions, denominator count & Subsets of derivatives entering backward & Direction and non-additivity of the gradient\\[2pt]
12 A0 detached states & Within-state data and initial weights & Denominator and optimizer history & FP32 and BF16 differences\\[2pt]
15 online trajectories & Initial model, training schedule and evaluator & Execution, noise or denominator & Visited-prefix entropy and test accuracy\\
\bottomrule
\end{tabular}
\end{table*}

\subsection{Arms and comparison units}
A0 uses native BF16 execution. A7 additionally perturbs sampling logits with Gaussian noise of standard deviation 0.5. Its logged probability is conditional on the realized noise. This arm deliberately changes the behavior policy and cannot isolate rounding alone. A5 uses the row-scaled reference below with a floating-point surrogate backward pass. All three have a detached arm. A later experiment adds the logged denominator to A0 and A7. A5 yields the same forward ratio under both definitions when the selected log probabilities agree.

Table~\ref{tab:design} distinguishes an intervention at a given state from an outcome under a changed policy. In particular, the pilot that decomposes gradient direction uses seed zero and a separate question pool. No peer-layout case is an observation in that pilot. The restricted step-50 router test in \S\ref{sec:adamw} is also distinct from the 80-tensor forks.

\subsection{A finite-precision execution reference}
\label{sec:contract}
We use an Ozaki-style decomposition \citep{ozaki2012,ootomo} to make projection sums insensitive to the tested partitioning changes. Each nonzero activation row or output-channel weight vector $v$ has an exponent $e_v$ chosen so that
$2^{e_v-1}\le\max_i|v_i|<2^{e_v}$. A zero vector receives zero digits. Starting at $u_0=v2^{-e_v}$, extract signed base-128 digits
\begin{equation}
\begin{aligned}
 d_r&=\operatorname{clip}_{[-127,127]}
    (\operatorname{roundEven}(128u_r)),\\
 u_{r+1}&=128u_r-d_r.
\end{aligned}\label{eq:ozaki}
\end{equation}
Three activation digits and two weight digits (A3W2) give six integer plane products. For $P_{rt}=\sum_k d^x_{rk}d^w_{tk}$ the reconstructed dot product is
\begin{equation}
2^{e_x+e_w-35}
\sum_{r=0}^2\sum_{t=0}^1 128^{3-r-t}P_{rt}.
\label{eq:reconstruct}
\end{equation}

\paragraph{Why the order check works.}
Expanding the recursion gives $v2^{-e_v}=\sum_{r=0}^{s-1}128^{-1-r}d_r+128^{-s}u_s$. Dropping the two residuals and multiplying the retained terms gives Eq.~\ref{eq:reconstruct}. Scales are set before tiling. For inner dimension $K$, the absolute values of a plane and the combined integer are bounded by $127^2 K$ and $127^2 K\sum_{r,t}128^{3-r-t}$, respectively. We check these against the INT32 and INT64 maxima. We widen before shifting. Integer sums within these bounds agree in any order. The same conversion and power-of-two rescaling in FP64, then FP32 and the output type, yields the same stored value. The finite digit expansion still omits terms.

\paragraph{Scope of the induction.}
Given equal embeddings and prior key--value entries, identical projections and causal attention arithmetic give equal attention outputs. Fixed normalization order, index-based tie breaking and a canonical expert accumulation order then give equal next-layer states. Induction over layers establishes the new cache entries, and induction over positions extends the claim to the sequence. This argument requires every operation just named to follow the same contract. Integer projections alone are insufficient. The reference log probability uses its contracted forward value with gradients supplied by the floating-point log-softmax graph.

\begin{figure*}[t]
\centering
\includegraphics[width=\textwidth]{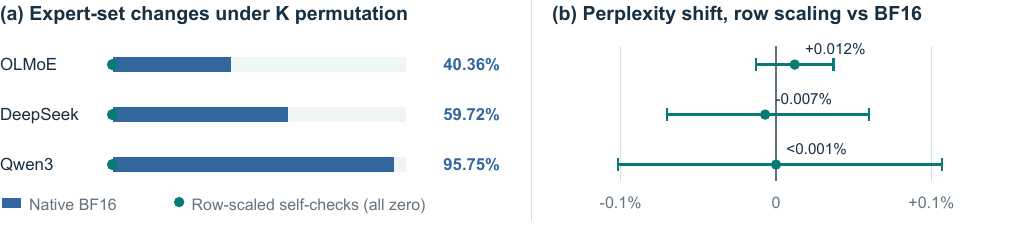}
\caption{\textbf{Reproducibility and numerical fidelity have separate controls.} (a) The fraction of positions with any changed expert set after permuting the summation dimension. Row-scaled checks also include a random split. (b) Paired perplexity changes against BF16 with article-clustered 95\% bootstrap intervals. Each comparison is within a model. Appendix~\ref{app:multimodel} separates earlier block-scaled runs from the row-scaled follow-up.}
\label{fig:multimodel}
\end{figure*}

\subsection{Checking the reference}
\label{sec:multimodel}
For $w=219/4096$ at row exponent $e_w=3$, Eq.~\ref{eq:ozaki} gives $d_0=1$ and $128u_1=-18.5$, so ties-to-even yields $d_1=-18$. The combined code $128d_0+d_1=110$ agrees with rounding $w2^{14-e_w}=109.5$. An early one-shot scaling test on an RTX 4090 produced the FP64 predecessor of $109.5$ and rounded to $109$. Across six synthetic matrices, constructing the power of two from exponent bits eliminated all 16,191 errors in 18,874,368 codes against an independent integer oracle. The residual path already agreed. Yet for one first-layer query projection, comparing the resulting A3W2 output with exact dot products of the original BF16 operands yielded 2,730 different rounded BF16 values in 161,792. The order control and the fidelity check answer different questions.

On WikiText-2 \citep{meritywikitext}, native summation-order changes produced set flips at 40.36\%, 59.72\% and 95.75\% of positions in OLMoE, DeepSeek and Qwen, respectively. The row-scaled checks produced none in 8,192 positions per model (Figure~\ref{fig:multimodel}). Tables~\ref{tab:app_ppl} and~\ref{tab:app_perturb} give the perplexity and routing controls. A simple batch resize on Qwen produced none in 32,768 native positions either. The order perturbation is a stress test. Differences in models, tokenizers, execution and hardware preclude a causal inference about depth.

On OLMoE we compared an RTX 4090 and an A100 at 32 positions from GSM8K, MATH-500, ARC-Challenge and IFEval \citep{cobbe,mathdata,math500,arcdata,ifeval}. The reference paths agreed on selected log probabilities, ordered routes and full-vocabulary digests. Across 4,868,433 online A5 positions, selected FP32 values, ordered routes and vocabulary fingerprints agreed. Fingerprints are compressed checks. Table~\ref{tab:scope} in Appendix~\ref{app:multimodel} lists the comparison units and parallel layouts.

\paragraph{Cost.}
The original A5 and A0 detached training loops processed 51.0 and 304.1 valid tokens/s, respectively. A separate A100 decode test compared two Ozaki implementations with integer key--value records cached in one versus all 16 layers. Appendix~\ref{app:systems} separates the timings by device and workload (Table~\ref{tab:app_sys}, Figure~\ref{fig:systems}).

\section{Beyond Routing Flips}
\label{sec:routes}
\subsection{Why current-position agreement is incomplete}
Among 5,103,103 valid positions in the 300 A0 logged batches, 15,911 had a nonzero advantage and lost their direct derivative to clipping. Of these, 11,170 differed in their current expert sets at one or more layers. The other 4,741 matched every current set, and 571 even matched the order at all 16 layers. We select these 4,741 positions before intervention. A token's prediction depends on preceding positions, so agreement at the current position leaves a large part of its causal input unspecified.

Set flips and silencing also have different position profiles. The mean set-flip rate rose from 27.02\% at the first generated token to 47.95\% at indices 256--319. The conditional silencing rate fell from 1.09\% to 0.35\%. The denominators are all valid positions and valid nonzero-advantage positions, respectively. Each seed contributes equally within a bin (Appendix~\ref{app:mech}, Figure~\ref{fig:mechanistic}c,d).

\subsection{Changing the scope of the replay}
\label{sec:routing_pos}
We retain the model, sampled tokens and probabilities, advantages and masks. We replace ordered expert IDs with the sampler's choices on selected positions and recompute gate weights. We reconstruct prompt routes by prefill and check prompt-end routes, first-token log probabilities and vocabulary fingerprints against the archive. This is an offline intervention related to Rollout Routing Replay (R3) \citep{replay}. We did not train a separate online R3 policy.

\begin{table}[t]
\centering\footnotesize
\caption{\textbf{Replay on the same 4,741 targets.} All targets were initially silent and matched their current expert sets. Restored means a nonzero direct derivative.}
\label{tab:replay_main}
\begin{tabular*}{\columnwidth}{@{\extracolsep{\fill}}lrrr@{}}
\toprule
Scope & Silent & Restored & Restored (\%)\\
\midrule
Current position & 4,741 & 0 & 0.00\\
Isolated prefix ($S$) & 309 & 4,432 & 93.48\\
Full batch ($B$) & 312 & 4,429 & 93.42\\
\bottomrule
\end{tabular*}
\end{table}

\paragraph{Current position.}
Replacing only the current IDs reproduced the native selected log probability on every target. All 4,741 stayed silent. For 571 the ordered IDs already matched, so replacing them is a no-op. For the other 4,170 only the order can change. An exact sum with correspondingly permuted weights is invariant to that order. Bitwise agreement in the tested execution is an empirical check. Over all 15,911 original events, current-only replay restored 8,298 and left 7,613 silent. The selected subgroup therefore provides a constrained baseline for the stronger prefix test.

\paragraph{Isolated prefix ($S$).}
We replay the focal answer's routes from the prompt through the prediction position. At every layer, outside this mask we restore native expert inputs, ordered routes and decoder outputs. Outer tensor shapes are unchanged, while the numbers of rows in individual expert groups may change. This restores 4,432 direct derivatives (Table~\ref{tab:replay_main}). Only 26 of the 4,741 target probabilities match the sampler in their stored log-probability words. Recovery of a nonzero coefficient is a weaker requirement than numerical identity.

\paragraph{Full batch ($B$).}
We replace the routes for all responses in each microbatch. Across the full population, 610 originally silent tokens remain silent and 1,033 previously active tokens become silent. The total is 1,643 (Table~\ref{tab:app_replay} gives the counts by seed). The isolated-prefix test cannot provide a new-event count outside its selected targets.

On those targets, 4,294 are active in both scopes and 174 are silent in both. Another 138 change from active to silent under $S\to B$ and 135 move in the opposite direction. The change in the count is $138-135=3$. The disagreement rate is $273/4{,}741=5.76\%$. Conditioning instead on silence in at least one scope gives $273/(138+135+174)=61.07\%$. Neither fraction estimates the frequency across all training positions. Appendix~\ref{app:layout} reports isolation checks and the paired interventions (Tables~\ref{tab:layout_cross} and~\ref{tab:layout_cases}).

\subsection{Do the assignments of other rows suffice?}
\label{sec:grouping}
We selected all four disagreements at step zero across the three seeds. The runs share the initial weights. Two cases were silent only in $S$, and two only in $B$. For each, we chose a distinct active-in-both control from its batch. Three controls use the same question as the corresponding disagreement.

\begin{figure*}[t]
\centering
\includegraphics[width=\textwidth]{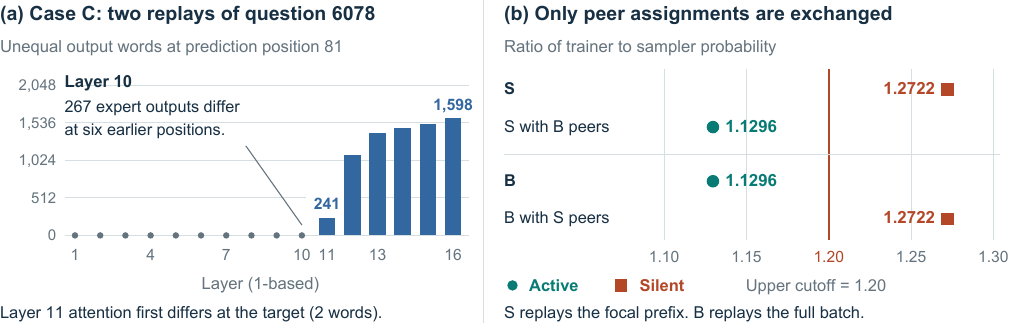}
\caption{\textbf{A discrepancy reaches the prediction position in Case C.} (a) Bars compare the two baselines at the target's \emph{layer output} (2,048 words). The first 267 unequal unweighted expert outputs occur at six earlier positions in layer 10. At the target, two words first differ in layer 11 attention and 241 at the output of that layer. (b) Changing the assignments of seven zero-valued peer responses switches the probability ratio across the positive-advantage cutoff in both directions. Ordered expert IDs agree throughout the focal prefix.}
\label{fig:casec}
\end{figure*}

\paragraph{Intervention.}
At each layer, we make a second call to the grouped expert kernel. We preserve the input values and ordered IDs of the recipient prefix. All other input values in the auxiliary call are zero. We vary only the assignments of those placeholder rows. We return the recomputed, unweighted expert outputs of the focal prefix to the recipient and let the forward pass continue. No probabilities or logits are copied. Recomputing with the original layout reproduces the recipient in all 16 directions across cases and controls.

\paragraph{Case A.}
Question IDs identify training examples. Answer slots, response indices and prediction positions start at zero, and layers start at one. In question 6615, seed 1, answer slot 6, token index 24 is predicted at sequence position 108. Its advantage is approximately $+1$, and $N=25{,}559$. The prefix-only ratio of 1.086858 yields $b_i=-4.2523\cdot10^{-5}$. Exchanging only the peers changes the ratio to 1.240729 and the derivative to zero. Starting at the full-batch layout and reversing the exchange restores the original nonzero derivative. In layer 7, 527 unweighted expert outputs first differ at 11 earlier positions. After mixing and residual addition, 31 differences remain at three positions. The first 30 target differences occur in layer 8 attention.

\paragraph{Case C tests the reverse direction.}
In question 6078, seed 3, slot 3, token index 4 is predicted at position 81. Here $A_i=1.732047$ and $N=27{,}943$. The identical ordered prefix routes lead to different unweighted expert outputs in layer 10 despite matched expert inputs and gate weights at that layer. The 267 differing words at six earlier positions leave seven differing output words at two earlier positions. The target still agrees. In the next layer two attention values at the target differ. By layer 16 the target has 1,598 unequal hidden coordinates. Its output vocabulary has 29,442 unequal logits out of 50,304.

In this case the prefix-only ratio of 1.272172 silences the derivative. The peer exchange lowers it to 1.129638 and restores $b_i=-7.0021\cdot10^{-5}$ (Figure~\ref{fig:casec}). Reversing the exchange silences the derivative. Copying only the initial divergent layer's expert outputs left both decisions unchanged. Observing the first discrepancy alone cannot establish that repairing that point would recover the other path.

\paragraph{All four cases.}
Changing only peer assignments reverses all eight directional decisions, matches seven opposite log probabilities and reproduces six full traces. Changing only later placeholders of the focal answer reverses none. Exchanging both groups reproduces all eight opposite traces. No control switches its decision. The four cases establish that grouping can suffice at this checkpoint. Their paired directions are dependent. The tests do not determine which instruction produced the numerical difference, or how many of the other 269 disagreements share the mechanism.

\section{Asymmetric Learning Signals}
\label{sec:signals}
\subsection{A denominator change on the same data}
We now hold each trainer computation fixed and change the old log probability in Eq.~\ref{eq:loss}. This differs from route replay, which can change the trainer computation itself. On the A0 detached trajectory of seed 2, a technical repeat recorded the full-vocabulary FP32 Shannon entropy of the trainer at 1,602,080 valid positions. It reproduced all 100 batches and weight fingerprints, the midpoint score of 178/256 and the final score of 957/1,319.

Within each batch we compute the 75th percentile of entropy over \emph{all} valid positions, then take positions at or above it (Q4). Positions of zero advantage enter the percentile and $N$ but contribute no mass. Evaluating the logged-denominator rule on this detached trajectory silences 6,924 positions. Q4 contains 6,111 of them (88.26\%) and the bottom quartile contains none. Yet the bottom quartile has more current set flips than Q4 (48.34\% versus 42.11\%). Figure~\ref{fig:mechanistic}a,b and Table~\ref{tab:app_2x2} separate counts from weighted mass within Q4.

\subsection{The exact two-tail condition}
\label{sec:two_by_two}
Let $E_+$ and $E_-$ average over positive and negative advantages with weights $w_i=|A_i|/N_i$, normalized separately within each sign. Here $N_i$ is the count in token $i$'s original batch. For each sign the sum of $w_i$ is its detached absolute derivative mass. Suppose both sums are positive. With no ties, define
\begin{equation}
\begin{aligned}
 M_\pm&=E_\pm[r],\\
 U_+&=E_+[r\ind\{r>u\}],&
 L_-&=E_-[r\ind\{r<l\}],\\
 P&=M_+-U_+,&B&=M_--L_- .
\end{aligned}\label{eq:tails}
\end{equation}
$P$ and $B$ are the retained positive- and negative-advantage masses relative to their own detached totals. For the implemented tie rule, add half the corresponding boundary mass to each removed tail. For $B>0$, write
\[
 \PNo=100(P/B-1).
\]
The notation refers to a relative percentage change in the positive-to-negative mass ratio. It differs from the ratio of the two reductions $(1-P)/(1-B)$, which is unstable if $B$ is near one.

\paragraph{Proposition 1 (exact condition).}
For $B>0$, the positive side retains a smaller fraction precisely when
\begin{equation}
     U_+-L_->M_+-M_- . \label{eq:condition}
\end{equation}
\emph{Proof.} Equation~\ref{eq:b} gives the absolute derivative as $w_i$ times the active multiplier. Subtracting the two averages in Eq.~\ref{eq:tails} yields $F=P-B=M_+-M_--U_++L_-$. The sign of $\PNo$ is the sign of $F$. \qedp

There is no general cancellation of $M_+-M_-$. At fixed context, for probability laws $p,q$ on common support and a nonnegative selection weight $W$ of positive finite $p$-mean,
\[
 \frac{E_p[W(q/p)]}{E_p[W]}=\frac{E_q[W]}{E_p[W]} .
\]
This equals one for constant weights. Reward or advantage conditioning can change the mean. Weighting by pre-action context alone preserves it when both conditional laws remain normalized. Trajectory-dependent weights additionally require specifying how the remaining actions and responses are distributed.

\paragraph{Proposition 2 (a sufficient symmetry assumption).}
Let the two sign-normalized weighted laws of $\delta=\log r$ coincide and be symmetric about zero. For $u=1+\epsilon$, $l=1-\epsilon$, $0<\epsilon<1$, assume zero mass at the thresholds, finite $E[e^\delta]$ and positive probability above $\tau_+=\log u$. Then $P<B$.

\emph{Proof.} Set $\tau_-=-\log l>\tau_+$. Under the common law the means cancel. Reflecting the lower tail gives
\begin{equation}
\begin{aligned}
 F={}&-E[e^\delta\ind\{\tau_+<\delta\le\tau_-\}]\\
      &-E[(e^\delta-e^{-\delta})\ind\{\delta>\tau_-\}]<0 .
\end{aligned}\label{eq:prop_bias}
\end{equation}
At least one term is strictly negative. The first term reflects unequal distances on the log scale. The second survives even for reciprocal bounds when the tail is populated. \qedp

Symmetry within each sign separately is insufficient. At $\epsilon=0.2$, assign the positive group masses $0.98,0.01,0.01$ on $0,0.2,-0.2$ and the negative group equal mass on $\pm0.25$. Then $P=0.98+0.01e^{-0.2}\approx0.988$ and $B=0.5e^{0.25}\approx0.642$. The direction reverses. The following estimates use Eq.~\ref{eq:tails} directly, without imposing either symmetry or Gaussianity.

\subsection{Similar counts, different retained masses}
The 274,104 nonzero-advantage Q4 positions in the technical repeat include 137,777 positive and 136,327 negative positions. Under PPO, 3,018 positive (2.19\%) and 3,093 negative (2.27\%) coefficients vanish. The positive side loses the larger \emph{mass}, 3.1654\% versus 1.6550\%. The ratio of the reductions is 1.91.

To see why, measure each token's change relative to its detached weight. A silent token contributes $-w_i$. An active token contributes $w_i(r_i-1)$. On the positive side the clipped upper tail, active lower tail and in-band positions respectively contribute $-2.3511$, $-0.5745$ and $-0.2398$ percentage points. On the negative side the corresponding contributions are $-2.4233$, $+1.0109$ and $-0.2426$. The 3,427 negative-advantage positions above 1.2 remain active and offset much of the clipped lower-tail loss. This decomposition uses detached weights for removed tokens. The removed tails in Eq.~\ref{eq:tails} instead measure the mass taken from the \emph{unclipped logged} rule.

\begin{table*}[t]
\centering\small
\caption{\textbf{Three rules on the same nonzero-advantage Q4 positions.} Counts are the numbers silenced. Loss is the reduction in total absolute coefficient mass relative to the detached rule. The final four columns give $\PNo$ in percent. The middle two replace one Gaussian tail integral by its measured value while retaining the other three Gaussian terms. No measured ratio tied its relevant FP32 bound.}
\label{tab:tailmain}
\begin{tabular*}{\textwidth}{@{\extracolsep{\fill}}llrrrrrrr@{}}
\toprule
Rule & Bounds & Positive & Negative & Loss & Gaussian & Upper only & Lower only & Empirical\\
\midrule
PPO & $[0.8,1.2]$ & 3,018 & 3,093 & 2.30\% & $-1.4691$ & $-1.5202$ & $-1.5002$ & $-1.5358$\\
LOG12 & $[1/1.2,1.2]$ & 3,018 & 4,581 & 2.83\% & $+0.9654$ & $+0.9131$ & $\mathbf{-0.5641}$ & $-0.5999$\\
LOG125 & $[0.8,1.25]$ & 1,801 & 3,093 & 1.82\% & $+0.5995$ & $\mathbf{-0.3824}$ & $+0.5678$ & $-0.3981$\\
\bottomrule
\end{tabular*}
\end{table*}

\subsection{Reciprocal bounds and the wrong predicted sign}
LOG12 raises the lower bound to $1/1.2$ and removes 1,488 additional negative coefficients. LOG125 raises the upper bound to 1.25 and restores 1,217 positive coefficients. Both narrow the gap between signs, but one increases and the other decreases total loss of coefficient mass (Table~\ref{tab:tailmain}). A separate analysis of A7 positions with certified high entropy (Eq.~\ref{eq:hbound} and Table~\ref{tab:app_bounds}) found pooled $\PNo$ values of $-12.73\%$ and $-12.66\%$ for these two rules, compared with $-17.06\%$ for PPO. A two-sided mask brought this statistic to $+0.32\%$ by removing 44.31\% of total mass. Near-balance alone is a poor design objective.

Do the first two moments explain the sign? We fit a Gaussian to each weighted law of the log ratio. The fitted means are $-0.004296$ and $-0.005526$ for the positive and negative groups, with respective standard deviations of $0.095395$ and $0.108179$. For $X\sim\mathcal N(\mu,\sigma^2)$, completing the square gives
\[
 E[e^X\ind\{X>a\}]
 =e^{\mu+\sigma^2/2}\Phi\!\left(\frac{\mu+\sigma^2-a}{\sigma}\right)
\]
for $\sigma>0$, where $\Phi$ is the standard normal CDF. Complementing gives the lower integral. The model predicts a positive $\PNo$ under both reciprocal bounds. Both measured values are negative.

Under LOG12 the empirical negative lower integral is 2.5965\%, below the fitted 4.0726\%. For LOG125, the positive upper integral rises from the fitted 1.1049\% to the observed 2.0704\%. Substituting the former alone reverses the LOG12 prediction. Substituting the latter alone reverses LOG125. These substitutions diagnose a statistic. They need not correspond to distributions preserving all other moments. Appendix~\ref{app:thresholds} (Table~\ref{tab:replace}) derives the exact substitution criterion and gives a ten-step block in which neither individual substitution suffices.

\subsection{Coverage across trajectories}
The expanded replay reconstructs full-vocabulary trainer entropy at 20,427,981 valid positions in 1,200 A0 and A7 batches. We apply both denominator choices to each trajectory's data. In Q4 the positive-to-negative ratio falls in every trajectory total and in 1,166 of 1,200 batches. All 34 exceptions come from native sampling. Pooled reduction ratios span 1.81--1.96 across the four groups (Table~\ref{tab:q4audit}). The groups share six initial batch pairs and contain repeated observations along dependent trajectories. The batch count measures within-run variation.

Forward records support the entropy comparisons. Optimizer state matched at 22 of 24 checkpoints. A7 logged seed 1 had FP32 differences at both checks despite matching BF16 copies. Excluding that trajectory changes the corresponding pooled reduction ratio from 1.8055 to 1.8054. Appendix~\ref{app:forks} details the scope of numerical verification. The next question requires the Jacobians in Eq.~\ref{eq:gradient}, which these coefficient totals do not measure.

\section{From Tokens to Parameter Gradients}
\label{sec:updates}
\subsection{A change of direction can dominate a change of length}
For a fixed linear backward map,
\[
 \norm{\Delta g}^2=\sum_{i,j}\Delta b_i\Delta b_j J_i^\top J_j .
\]
The cross terms depend on how the action derivatives align. Token counts and absolute coefficient masses omit those terms. Even the norms of the two resulting gradients do not determine their difference. For nonzero gradients $D,P$ at angle $\theta$,
\[
 \norm{P-D}^2=(\norm{P}-\norm{D})^2+
 2\norm{P}\norm{D}(1-\cos\theta).
\]

We use a separate frozen preliminary batch of 16 questions, 128 answers and 27,051 valid generated positions (83 EOS). Here and in this section, $D$ denotes the detached gradient and $P$ the clipped logged gradient. On the 80 trainable tensors, before global norm clipping, their lengths are 0.64795 and 0.62665. The length falls by only 3.29\%, while $\norm{P-D}/\norm{D}=33.05\%$. The gradients form an angle of $19.25^\circ$. These are measurements of two vectors computed on the same data.

\subsection{Holding the graph fixed and changing derivatives}
Of 19,971 local derivatives that changed in real value, 88 became zero (35 positive and 53 negative advantages). The other 19,883 changed magnitude. We keep all rows and the same $N$. For each question, six backward passes share its forward graph and have separate gradient buffers.
\begin{itemize}
\item $D$ and $P$ are the two endpoints. A control $H$ uses the logged loss implementation with a detached copy of the trainer probability.
\item $S$ replaces only the 88 affected coefficients in $D$ with zeros. $R$ changes only the remaining positions from their detached to logged values.
\item $U$ uses the logged probability ratio without PPO clipping, including on those 88 positions.
\end{itemize}
These vector labels are local to the gradient experiment. The two formal passes reverse the order of the six branches. They return the same recorded gradients. Independently rebuilt graphs reproduce the endpoints. Repetition checks consistency on this input. They do not increase the number of batches.

Define the component of the change orthogonal to $D$ and a signed projection on it by
\begin{equation}
\begin{aligned}
 q&=(P-D)-\frac{\langle P-D,D\rangle}{\norm{D}^2}D,\\
 T(x)&=\frac{\langle x,q\rangle}{\norm{q}^2}.
\end{aligned}\label{eq:turn}
\end{equation}
Here $\norm q=0.2066041$ and $T(P-D)=1$. $T$ is defined when $D$ and $q$ are nonzero. It can be negative or greater than one. Its axis is chosen from the observed endpoints. It measures neither a fraction of squared norm nor a fraction of corrected answers.

\begin{figure*}[t]
\centering
\includegraphics[width=\textwidth]{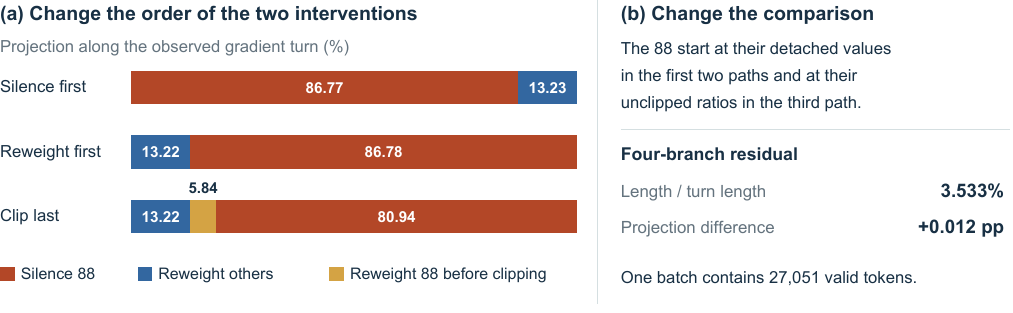}
\caption{\textbf{Three paths between the same gradient endpoints.} Each bar sums to 100\% by telescoping projections. In the first two paths, the red segment sets 88 \emph{detached} coefficients to zero, with other coefficients held at different values. The third first reweights those 88 (gold), then clips the \emph{logged} coefficients (red). The residual at right has a measurable length but a small signed projection along the observed turn.}
\label{fig:turn}
\end{figure*}

\paragraph{Two backgrounds.}
Switching only the 88 positions gives $100T(S-D)=86.76735$. Switching them after changing the remaining positions gives $100T(P-R)=86.77935$. With the logged ratio already in place, turning clipping on gives $100T(P-U)=80.94365$. The difference arises because the unclipped ratios first reweight those same positions. The path $D\to R\to U\to P$ yields 13.22065, 5.83570 and 80.94365 percentage points. Their sum is exact up to reporting precision because $T$ is linear in its argument (Figure~\ref{fig:turn}).

\paragraph{Why a small set can matter.}
When one of eight binary rewards differs from the others, the minority response has seven times the absolute standardized advantage of a majority response. In the pilot, seven of the 88 silent positions account for 50.16\% of their squared coefficient change by this mechanism. In a separate offline calculation on 300 A0 detached batches, minority positions exceed half in only 63 batches, with a pooled share of 33.92\%. That calculation concerns local coefficients alone. The parameter-space projection has been measured on one batch.

\subsection{Testing the linear prediction}
\label{sec:residual}
At each position the stored derivative pair for $S,R$ is a permutation of that for $D,P$. An exact common linear map must preserve their sums. The measured result is
\begin{equation}
\begin{aligned}
 \eta&=P-S-R+D,\\
 \norm{\eta}&=0.007299624,\qquad
 \norm{\eta}/\norm{q}=3.53315\%.
\end{aligned}\label{eq:residual}
\end{equation}
The difference $100[T(P-R)-T(S-D)]=100T(\eta)$ is only $+0.011995$ percentage points. Agreement along this axis therefore coexists with a failure of vector addition. Reporting a unique additive attribution would suppress that failure.

\paragraph{A lower bound on model error.}
Suppose a candidate linear backward map approximates the four observed gradients with Euclidean errors at most $e$. Its predicted residual vanishes, so subtracting the predictions and applying the triangle inequality gives $\norm\eta\le4e$. Hence $e\ge\norm{\eta}/4\approx0.001825$. This rules out exact joint linearity of the four recorded outputs. It does not identify where rounding entered.

\paragraph{What can be localized.}
A short CPU reconstruction with real model weights uses the original four sets of incoming derivatives for eight prediction positions. At the last attention layer the exact dot products for key and value gradients preserve the four-way identity. Rounding only their final exact sums to BF16 misses 13 and 18 observed words. Sequential FP32 accumulation followed by BF16 reproduces all 1,081,344 output words (Table~\ref{tab:cpu}). All eight CPU log probabilities differ from their historical A100 counterparts. This establishes a compatible arithmetic explanation on the local graph. The first divergent operation in the original batch remains unknown. Appendix~\ref{app:accumulation} derives a test for the hypothesis that only accumulation across questions matters.

\subsection{Twelve single-update comparisons}
At steps 0, 25, 50 and 75 of each A0 detached trajectory we retain weights, optimizer state, inputs, masks, rewards, advantages, microbatch order and the training forward pass. We evaluate both denominators. The relative pre-clip gradient gap spans 27.56--58.98\% and the angle spans $15.99^\circ$--$35.30^\circ$ (Table~\ref{tab:forks}). These comparisons measure the total denominator effect. They do not repeat the 88-position decomposition. Only at step zero does the logged branch start from the same state and data as the corresponding online logged arm. The other nine logged updates are single-step counterfactuals.

\section{Optimizer State and Quantized Writeback}
\label{sec:adamw}
\subsection{Holding the state fixed within an update}
Each denominator branch clips its own full parameter gradient by global norm. For that clipped gradient $g$, let $t$ denote the index of the update about to be taken. With zero weight decay, the coordinatewise idealized AdamW update is
\begin{equation}
\begin{aligned}
 m^+&=\beta_1 m+(1-\beta_1)g,\\
 v^+&=\beta_2 v+(1-\beta_2)g^2,\\
 a_t(g)&=-\alpha\frac{m^+/(1-\beta_1^t)}
                   {\sqrt{v^+/(1-\beta_2^t)}+\varepsilon_a}.
\end{aligned}\label{eq:adam}
\end{equation}
The stored master is FP32 and the model reads a rounded BF16 copy. We compare the two branches after starting them at identical weights and states. Let $d_{32}$ denote the Euclidean distance between resulting masters, $d_{16}$ the distance between corresponding BF16 copies, and $C_{16}$ the count of unequal BF16 words. None measures downstream loss.

In the nine noninitial full-model forks, using the inherited moments and clock (Hot) yields more FP32 word differences and fewer BF16 word differences than clearing both moments and resetting the clock (Fresh). Hot yields unequal FP32 words in 99.25--99.60\% of coordinates and unequal BF16 words in 0.73--1.27\%. The respective Fresh ranges are 61.53--75.71\% and 3.03--5.28\%. Resetting only the first moment produces changes in both directions across states.

\paragraph{A zero policy gradient can still move the model.}
With $g=0$, Eq.~\ref{eq:adam} retains a multiple of the previous first moment. In a separate two-question continuation after 50 updates, all 16 answers in the second batch were correct. At version 51 all 80 current gradient tensors were zero, yet the update changed 11,341,554 BF16 weights. Supplying explicit zeros reproduced the update and reduced the measured segment through cache invalidation from 9.721 to 2.397 seconds. Omitting the optimizer step would change its state.

\subsection{Separating moment resets from the update clock}
A separate 64-position last-router probe uses the state after 50 updates. Its CUDA computation compares an aligned ratio with a controlled shift from archived log-probability gaps, using one-sided clamp operations. It then moves the gradients to CPU for a single-router AdamW comparison. These branches have a different construction and boundary convention from the full training objective. For the following sensitivity test we fix the 131,072 starting weights and both saved, individually clipped gradients per seed. We cross retention of each moment with the clock value, producing eight interventions. We evaluate Eq.~\ref{eq:adam} in FP64, write the master to FP32 and round to BF16. Both Hot BF16 outputs agree with their archived values in each seed. This check does not require the intermediate FP32 arithmetic to match the original fused kernel.

\begin{table}[t]
\centering\footnotesize
\caption{\textbf{Eight state interventions on one router.} Entries are FP32 branch distances divided by the Hot distance within each seed. A zero clears that moment. The last two rows retain a nonzero first moment with zero second moment, an artificial stress test.}
\label{tab:reset}
\setlength{\tabcolsep}{3pt}
\begin{tabular*}{\columnwidth}{@{\extracolsep{\fill}}ccrrrr@{}}
\toprule
First & Second & $t$ & Seed 1 & Seed 2 & Seed 3\\
\midrule
$m$ & $v$ & 51 & 1.0000 & 1.0000 & 1.0000\\
$m$ & $v$ & 1 & 1.4114 & 1.4110 & 1.4113\\
0 & $v$ & 51 & 0.9973 & 0.9736 & 0.9820\\
0 & $v$ & 1 & 1.4075 & 1.3736 & 1.3859\\
0 & 0 & 51 & 7.4318 & 9.9509 & 3.2627\\
0 & 0 & 1 & 10.6652 & 14.5112 & 4.6233\\
\midrule
$m$ & 0 & 51 & 3,070.24 & 9,190.78 & 835.60\\
$m$ & 0 & 1 & 20,423.69 & 83,928.39 & 7,362.31\\
\bottomrule
\end{tabular*}
\end{table}

Clearing $m$ alone changes the distance little (Table~\ref{tab:reset}). Keeping $m$ and clearing $v$ creates an artificial large displacement. With positive moment decay factors and zero initialization, an exactly zero second moment requires all past gradients to have been zero in that coordinate. Such a history also has $m=0$. The two stress rows are outside this reachable set in exact arithmetic. Also, retaining any nonzero moment at $t=1$ creates a counterfactual initial state.

Let $d(m,v,t)$ denote the master distance. The exact ratio for Fresh relative to Hot factors as
\[
 \frac{d(0,0,1)}{d(m,v,51)}
 =\frac{d(0,0,51)}{d(m,v,51)}
  \frac{d(0,0,1)}{d(0,0,51)} .
\]
The second factor changes the clock \emph{after} both moments are cleared. It is 1.4351, 1.4583 and 1.4170 across seeds. In seed 2, multiplying the first factor by the clock-only ratio at the original moments gives $9.9509\times1.4110\approx14.04$. The conditional product gives 14.51. These are paired distances after FP32 writeback.

\paragraph{Why a single-gradient factor can mislead.}
With both moments cleared, put $K=\sqrt{(1-\beta_2^{51})/(1-\beta_2)}$ and $C=(1-\beta_1^{51})/[(1-\beta_1)K]$. For a positive scalar gradient $g=\varepsilon_a x$, the ideal updates at $t=1,51$ are $-\alpha x/(x+1)$ and $-\alpha x/[C(x+K)]$. Subtracting the two branches at each clock for distinct $x,y>0$ gives
\[
 \frac{|a_1(\varepsilon_a x)-a_1(\varepsilon_a y)|}
 {|a_{51}(\varepsilon_a x)-a_{51}(\varepsilon_a y)|}
 =\frac{C}{K}\frac{(x+K)(y+K)}{(x+1)(y+1)} .
\]
For $x=100,y=101$ the individual magnitudes grow by factors of 1.496 and 1.495, yet their separation shrinks to 0.225 of its previous value. This scalar example precedes writeback. The measured norm also depends on the gradient pairs in other coordinates and on rounding.

At Fresh, Eq.~\ref{eq:adam} simplifies to $-\alpha g/(|g|+\varepsilon_a)$. For large $|g|/\varepsilon_a$ the sign dominates. Coordinates with opposite gradient signs account for 99.79\%, 98.43\% and 99.91\% of the squared difference of unrounded Fresh displacements. In seed 2 the larger master distance nevertheless yields only 142 unequal BF16 words, compared with 171 under Hot.

\subsection{Grid position and reversals of order}
\begin{figure*}[t]
\centering
\includegraphics[width=\textwidth]{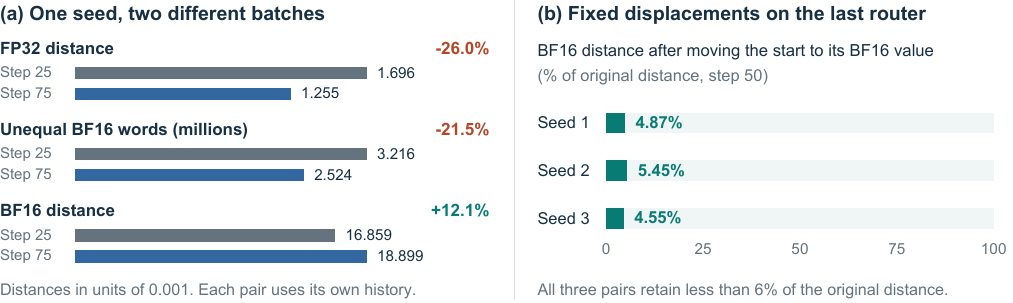}
\caption{\textbf{Rounding depends on the starting position.} (a) Each distance compares two branches at the same state across all 80 tensors. Different states enter the two rows in each pair. (b) A separate final-router experiment holds both unrounded displacements fixed and replaces the starting master by the exact value of its rounded copy. The two panels have different scopes.}
\label{fig:grid}
\end{figure*}

For finite numerical values, let $\mathcal I$ contain the coordinates whose BF16 words disagree and let $h_j$ be the numerical gap at coordinate $j$. For $C_{16}>0$,
\[
 d_{16}=\sqrt{C_{16}}\,
 \sqrt{\frac{1}{C_{16}}\sum_{j\in\mathcal I}h_j^2}.
\]
This identity separates the count of disagreements from their root mean square size. For seed 1 at steps 25 and 75, $d_{32}$ fell 26.0\% and $C_{16}$ fell 21.5\%, but $d_{16}$ rose 12.1\%. The RMS gap per unequal word rose from $9.40$ to $11.90$ in units of $10^{-6}$. The nine noninitial states yield 36 unordered pairs. In 12 pairs, ordering by $d_{32}$ and ordering by $d_{16}$ give opposite rankings. These pairs share observations (Figure~\ref{fig:teaser}b).

A scalar illustration explains why rounding permits reversal. Near 1.5 the BF16 spacing is $h=2^{-7}$. Two values at $1.5\pm0.4h$ round together. Two closer values at $1.5+0.49h$ and $1.5+0.51h$ round apart. The relevant feature is distance to the rounding midpoint in addition to the separation between values.

To test this dependence, hold both last-router Hot displacements fixed and move each common FP32 starting value to the BF16 number to which it rounds. Reapply both displacements and the same conversions. Only 4.87\%, 5.45\% and 4.55\% of the original BF16 distances remain (Figure~\ref{fig:grid}). This intervention isolates starting position for the saved router. The cross-step ranking reversal uses different batches and states and does not identify a single cause. We did not measure behavior on held-out prefixes for the twelve full-model forks.

\section{Online Training Outcomes}
\label{sec:campaign}
\subsection{Design and the unit of uncertainty}
The initial study assigned three seeds to each of A0 detached, A5 and A7 detached. A later six-run study used the same seeds and schedules for A0 logged and A7 logged. The latter contrast was fixed before running the follow-up, with the earlier endpoints already known and the controls run at an earlier time. Every run uses 100 updates and one common greedy BF16 evaluator on all 1,319 GSM8K test questions \citep{cobbe}, with a cap of 512 generated tokens per item. Initial accuracy was 41.47\%. Table~\ref{tab:endpoints} reports all fifteen counts and training-step times. The RunPod environment and code changed between phases, so these timings cannot isolate the cost of changing the denominator.

Three seeds provide three trajectory-level replications per arm within the training budget. Shared test items permit item comparisons but do not replicate training. The archived correctness vectors allow direct reconstruction of all endpoint counts. Neither the technical repeat nor the single-step branches enter these intervals. With three observations per arm the distributional assumptions underlying $t$ intervals are difficult to assess.

\begin{figure*}[t]
\centering
\includegraphics[width=\textwidth]{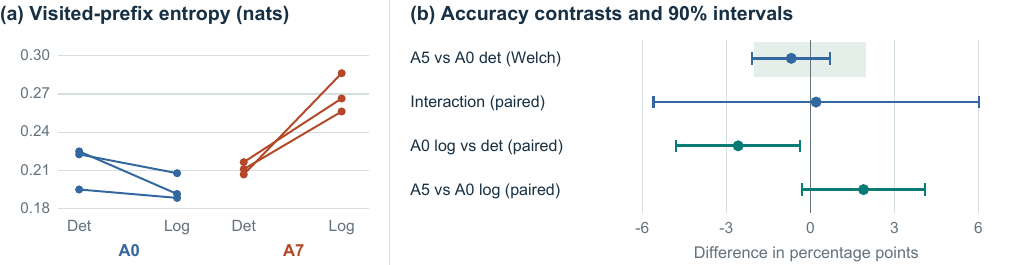}
\caption{\textbf{Trajectory summaries and held-out performance.} (a) Each segment links the terminal mean trainer entropy of the two denominator arms for one seed. Each policy uses its own visited prefixes, steps 90--99. (b) Accuracy contrasts in percentage points. The first uses a Welch interval and the shaded band denotes its preselected $\pm2$ point margin. The other three pair seeds. The bottom two are exploratory.}
\label{fig:entropy_trajectories}
\end{figure*}

\subsection{What the two primary comparisons estimate}
\paragraph{Execution with the detached denominator.}
Among 5,050,044 A0 detached positions, 4,558,868 (90.3\%) differed in FP32 selected log probability. Even with matching ordered experts across all layers at the current position, 376,367 of 423,866 (88.79\%) differed. By contrast A5 recorded no such differences. A two-sided gap $|\delta|>\log(1.01)$ occurred at 17.9\% of A0 detached positions and 31.6\% of A7 detached positions. For these arms this is a diagnostic because the actual loss ratio is one.

The preregistered comparison uses an unpaired Welch interval even though the seeds share sampling keys. A5 minus A0 detached is $-0.68$ percentage points (pp), 90\% CI $[-2.08,+0.71]$. The lower limit falls outside the planned $(-2,+2)$ margin. The noisy detached control differs from native by $-0.05$ pp, with interval $[-2.22,+2.12]$. Neither the improvement nor the equivalence criteria in Appendix~\ref{app:online} are met.

\paragraph{An interaction with the denominator.}
For seed $j$ and arm $a$, let $\Delta_{aj}$ be the logged minus detached accuracy in pp. A0 changes by $-19,-53,-30$ correct items. A7 changes by $-66,-40,+12$. The paired interaction therefore has observations
\[
 I_j=\Delta_{7j}-\Delta_{0j}
 =\frac{100}{1319}(-47,13,42)_j .
\]
These are $-3.56,+0.99,+3.18$ pp. The sample mean is $+0.2022$ pp and its standard error is $1.9868$ pp. With $t_{0.95,2}=2.920$, the two-sided 90\% interval is
\[
 \bar I\pm t_{0.95,2}\,\frac{s_I}{\sqrt3}
 =[-5.60,+6.00]\ \text{pp}.
\]
The two-sided test gives $p=0.928$. The data remain compatible with a substantial differential effect in either direction. This interval does not establish equivalence, give a posterior probability for an effect, or describe A5.

A0 logged minus A0 detached is $-2.58$ pp, with an exploratory 90\% paired interval of $[-4.80,-0.36]$ and a 95\% interval of $[-5.85,+0.69]$. Reading the 90\% result in isolation would conceal sensitivity to the interval level and to exploratory selection. Appendix~\ref{app:forensics} groups item changes by A5 consensus (Figure~\ref{fig:forensics}, Table~\ref{tab:app_forensics}).

\subsection{Why trajectories can depart from local comparisons}
\label{sec:entropy_trajectories}
The mean terminal entropy falls in all three A0 logged runs relative to their detached counterparts and rises in all three A7 logged runs (Figure~\ref{fig:entropy_trajectories}). The observed prefixes differ across policies. These measurements combine changes in the probability distribution at a context and changes in the contexts encountered.

We can exactly decompose a different quantity, total absolute coefficient mass. Let $M(\tau,k)$ sum mass on trajectory $\tau$ under rule $k$, with $d$ for detached and $s$ for logged. Evaluate each rule on each trajectory and use the same scale, $M(\tau_d,d)=100$. Averaging the two possible orders of substitution gives
\begin{equation}
\begin{aligned}
 C_{\rm rule}&=\tfrac12\sum_{\tau=\tau_d,\tau_s}[M(\tau,s)-M(\tau,d)],\\
 C_{\rm traj}&=\tfrac12\sum_{k=d,s}[M(\tau_s,k)-M(\tau_d,k)] .
\end{aligned}\label{eq:shapley}
\end{equation}
Expanding the sums cancels the off-diagonal terms. The result is $M(\tau_s,s)-M(\tau_d,d)$. In A0 seed 2 the rule contributes $-0.565$ pp and the trajectory $-9.007$ pp as groups with mixed rewards fall from 980 to 893 of 1,600. In A7 seeds 2 and 3 the trajectory contributes $+8.661$ and $+5.247$ pp despite negative rule terms. This identity accounts for coefficient mass. It supplies no mediation estimate for accuracy or entropy.

\section{Related Work, Discussion and Conclusion}
\label{sec:discussion}
\subsection{Related work}
\paragraph{Execution alignment.}
\citet{vexact} use the zero-mismatch reference VeXact to identify effects on optimization and training stability. Batch-invariant inference \citep{he2025nondeterminism}, deterministic execution across parallel configurations \citep{tbik}, aligned serving and training implementations \citep{consistent,panda2026mismatch} and FP16 execution \citep{qifp16} target related sources of disagreement. IsoMoE \citep{isomoe} studies placement invariance for distributed expert execution. Our row-scaled arithmetic supplies an execution control whose approximation error we measure separately. The central question is what can still differ when a weaker diagnostic, such as expert identity, agrees.

\paragraph{Discrete and continuous routing.}
R3 \citep{replay} reuses rollout routing during training. The full-batch comparison here replays expert IDs while recomputing gates on fixed responses. The isolated prefix and placeholder interventions ask which other rows can affect the focal derivative. \citet{gu2026routemediated} studies route-mediated damage under simulated KV quantization. We instead read out clipping of an action derivative under same-version rescoring. Smooth or continuous routers \citep{remoe,smoothsmoe} also change the unperturbed policy. These approaches would require their own controlled comparisons.

\paragraph{Entropy, clipping and off-policy correction.}
\citet{parkclip} show that the two sides of clipping bias entropy in opposite directions. High-entropy actions can be particularly consequential in reasoning tasks \citep{wangentropy}. Entropy-preserving updates \citep{petrenko}, alternative clipping schemes \citep{dapo,cispo} and corrections for mismatch \citep{cis,dlc} motivate studying which tokens remain active. Group-relative gradients can also fail to cancel at shared tokens \citep{ding26}.

BAPO \citep{bapo} adjusts clipping bounds using the balance of rollout-probability-weighted surrogate contributions. We measure local derivatives with respect to the selected log probability, normalizing each sign by its own detached mass. A positive token above the upper bound still contributes a nonzero constant to the clipped surrogate but has zero direct derivative. The two-tail condition characterizes a derivative statistic. It neither proposes adaptive bounds nor guarantees an unbiased parameter gradient.

\paragraph{Moving from probabilities to updates.}
Sampler Replay \citep{sampler26} uses recorded hidden states, logits and routing to approximate the gradient of the sampler. We use trainer-side Jacobians to measure a finite change in loss coefficients. Optimizer-aware attribution \citep{bsghost} studies the behavioral effect of changing data weights. Fair Cast \citep{faircast} studies loss of RL updates under BF16 rounding. We compare the joint effect of two denominator choices on pairs of stored weights, distinguishing changed-word counts, numerical distances and the position of a shared starting value in its rounding cell.

\subsection{Limits and decisive next measurements}
\label{sec:limitations}
We tested four disagreements at one checkpoint. A prospective study could sample positions with and without disagreement at several checkpoints, fix the focal routes, randomize the peer layout and read out the same batch through local derivatives, full gradients and a shared optimizer state. It should retain the assignments and original words so that a first differing operation can be located. An aligned grouped kernel would be a useful intervention on the proposed mechanism.

The gradient decomposition uses one preliminary batch. The 12 branches provide wider coverage of the net denominator contrast. Replicating the decomposition on unseen batches, including batches in which the silent positions carry little coefficient change, would test whether its large projection generalizes. Capturing per-question gradient bounds would also permit the falsification test in Appendix~\ref{app:accumulation}.

A separate use of a consistent reference is to locate injected cache errors. The cross-path reference and a second BF16 run with the same layout each located all 12 material fault onsets. The matched-layout check took less time (Figure~\ref{fig:app_kv_blind}). Appendix~\ref{app:aux} reports these diagnostics alongside auxiliary checks on rewards, response truncation and zero-advantage groups.

The online comparison uses one math task, frozen experts and three seeds per arm. It leaves open the effects of adapting expert weights, using noise-marginal probabilities and training with online R3. A new online comparison should use concurrent controls, additional independent seeds and a fixed evaluation plan. Historical replay cannot replace those runs. Appendix~\ref{app:pending} outlines two more focused comparisons.

\subsection{Conclusion}
The same ordered expert prefix can give opposite clipping decisions when the assignments of other rows change. Nearly equal counts of silent positions can conceal different individual decisions. Even a well-reproduced projection of the gradient change can coexist with a non-additive vector residual, and the order of update discrepancies can reverse at writeback. The practical implication is to compare the quantity consumed by the next operation, retaining the identities and values of the affected examples. Whether tighter alignment improves held-out accuracy remains unresolved.

\section*{Impact Statement}
A training system can appear reproducible by one measure while producing different updates. Checking the learner's actual inputs and outputs can prevent costly reruns and unsupported performance claims. Conversely, using a high mismatch rate as a reason to discard training examples could remove useful signals. We have no evidence that any of the local interventions improves deployed behavior.
\section*{Use of Generative AI}
OpenAI's ChatGPT contributed to discussions of the research questions, experimental design and mathematical derivations. OpenAI's Codex helped implement experiments, derive and check formulas, analyze recorded runs and generate figures. It also drafted and revised substantial portions of the manuscript. Google's Gemini critiqued the mathematical arguments, experimental comparisons and presentation, and suggested revisions to the text and figures.
{\small\raggedright\interlinepenalty=10000
}
\clearpage
\appendix
\onecolumn
\section{Perplexity, Routing and Parallel Execution Across Three Models}
\label{app:multimodel}

The three panels use OLMoE-1B-7B-0924 (16 layers, A100), DeepSeek-V2-Lite (26 layers, H100) and Qwen3-30B-A3B-Base (48 layers, H100) \citep{olmoe,deepseek_v2_lite,qwen3}. Earlier DeepSeek and Qwen order tests scaled 128-element blocks. The H100 follow-up used row scaling and 16 windows of 512 tokens per model at batch size eight. Final hidden-state and cross-entropy digests agreed on all windows under permutation and random splitting. Table~\ref{tab:app_ppl} reports the earlier fidelity panels with 10,000 paired article-cluster bootstrap resamples.
\begin{table}[!htbp]
\centering
\caption{\textbf{WikiText-2 perplexity fidelity across three MoE architectures.} Full OLMoE uses all 563 windows (61 articles, $288{,}256$ tokens); subset panels use 64 windows (45 articles, $32{,}768$ tokens). The two-sided intervals and one-sided upper limits are separate bootstrap summaries.}
\label{tab:app_ppl}
\footnotesize
\setlength{\tabcolsep}{4pt}
\resizebox{\linewidth}{!}{%
\begin{tabular}{@{}llrrrrr@{}}
\toprule
Model (Stage, GPU) & Configuration & PPL & $\Delta\mathrm{ppl}$ vs.\ BF16 & 95\% CI & 95\% Upper & $\Delta\mathrm{ppl}$ vs.\ Exact \\
\midrule
OLMoE-0924 (563 win., A100) & \texttt{base} (BF16) & $9.9303$ & --- & --- & --- & $-0.022\%$ \\
 & \texttt{int\_s1\_row} (1-digit ablat.) & $10.2586$ & $+3.306\%$ & $[+3.042,+3.707]\%$ & $+3.630\%$ & $+3.284\%$ \\
 & \texttt{int\_a3w2\_kblock} & $9.9294$ & $-0.009\%$ & $[-0.035,+0.016]\%$ & $+0.012\%$ & $-0.030\%$ \\
 & \texttt{int\_a3w2\_row} & $9.9314$ & $+0.012\%$ & $[-0.013,+0.037]\%$ & $+0.032\%$ & $-0.010\%$ \\
\midrule
DeepSeek-V2-Lite (64 win., H100) & \texttt{base} (BF16) & $9.3850$ & --- & --- & --- & $+0.014\%$ \\
 & \texttt{int\_s1\_kblock} (1-digit) & $9.4448$ & $+0.637\%$ & $[+0.489,+0.797]\%$ & $+0.770\%$ & $+0.652\%$ \\
 & \texttt{int\_a3w2\_kblock} & $9.3868$ & $+0.019\%$ & $[-0.036,+0.082]\%$ & $+0.071\%$ & $+0.034\%$ \\
 & \texttt{int\_a3w2\_row} & $9.3843$ & $-0.007\%$ & $[-0.070,+0.060]\%$ & $+0.049\%$ & $+0.007\%$ \\
\midrule
Qwen3-30B-A3B (64 win., H100) & \texttt{base} (BF16) & $8.1498$ & --- & --- & --- & $+0.048\%$ \\
 & \texttt{int\_s1\_kblock} (1-digit) & $8.1564$ & $+0.082\%$ & $[-0.105,+0.271]\%$ & $+0.240\%$ & $+0.129\%$ \\
 & \texttt{int\_a3w2\_kblock} & $8.1467$ & $-0.038\%$ & $[-0.184,+0.101]\%$ & $+0.080\%$ & $+0.010\%$ \\
 & \texttt{int\_a3w2\_row} & $8.1498$ & $<0.001\%$ & $[-0.102,+0.107]\%$ & $+0.089\%$ & $+0.048\%$ \\
\bottomrule
\end{tabular}%
}
\end{table}

\begin{table}[!htbp]
\centering
\caption{\textbf{Full-model routing flip rates and bitwise hidden-state/cross-entropy equality under batch-size, Split-$K$, and $K$-order perturbations.} On Qwen3-30B-A3B-Base (H100), plain BS1v8 gave no set flips ($0/32{,}768$), whereas Split-$K$ and $K$-order flipped $95.35\%$--$95.75\%$ of tokens in BF16 and $0/8{,}192$ under Ozaki.}
\label{tab:app_perturb}
\footnotesize
\setlength{\tabcolsep}{4pt}
\resizebox{\linewidth}{!}{%
\begin{tabular}{@{}lllrrrr@{}}
\toprule
Model (Layers, GPU) & Arm & Perturbation & Flipped / Total & Any Layer & Max Single L & Hid./CE Equal \\
\midrule
OLMoE-0924 (16L, A100) & BF16 (\texttt{base\_splitk}) & Split-$K$ (BS1v8) & $12{,}770/32{,}768$ & $38.971\%$ & $5.893\%$ & $0.000/0.000$ \\
 & BF16 (\texttt{base}) & $K$-order self-check & $13{,}225/32{,}768$ & $40.359\%$ & $6.128\%$ & $0.000/0.000$ \\
 & Ozaki (\texttt{int\_a3w2\_row}) & $K$-order + random split & $0/8{,}192$ & $0.000\%$ & $0.000\%$ & $1.000/1.000$ \\
 & Ozaki (\texttt{int\_a3w2\_kblock}) & $K$-order / Split-$K$ & $0/32{,}768$ & $0.000\%$ & $0.000\%$ & $1.000/1.000$ \\
\midrule
DeepSeek-V2-Lite (26L, H100) & BF16 (\texttt{base\_native}) & BS1 vs.\ BS8 & $17{,}776/32{,}768$ & $54.248\%$ & $7.184\%$ & $0.000/0.000$ \\
 & BF16 (\texttt{base\_splitk}) & Split-$K$ (BS1v8) & $4{,}836/8{,}192$ & $59.033\%$ & $7.886\%$ & $0.000/0.000$ \\
 & BF16 (\texttt{base}) & $K$-order self-check & $4{,}892/8{,}192$ & $59.717\%$ & $7.764\%$ & $0.000/0.000$ \\
 & Ozaki (\texttt{int\_a3w2\_kblock}) & BS1v8 & $0/32{,}768$ & $0.000\%$ & $0.000\%$ & $1.000/1.000$ \\
 & Ozaki (\texttt{int\_a3w2\_kblock}) & $K$-order self-check & $0/8{,}192$ & $0.000\%$ & $0.000\%$ & $1.000/1.000$ \\
 & Ozaki (row, follow-up) & $K$-order + random split & $0/8{,}192$ & $0.000\%$ & $0.000\%$ & $1.000/1.000$ \\
\midrule
Qwen3-30B-A3B (48L, H100) & BF16 (\texttt{base\_splitk}) & Split-$K$ (BS1v8) & $7{,}811/8{,}192$ & $95.349\%$ & $16.125\%$ & $0.000/0.000$ \\
 & BF16 (\texttt{base}) & $K$-order self-check & $7{,}844/8{,}192$ & $95.752\%$ & $15.942\%$ & $0.000/0.000$ \\
 & Ozaki (\texttt{int\_a3w2\_kblock}) & $K$-order self-check & $0/8{,}192$ & $0.000\%$ & $0.000\%$ & $1.000/1.000$ \\
 & Ozaki (row, follow-up) & $K$-order + random split & $0/8{,}192$ & $0.000\%$ & $0.000\%$ & $1.000/1.000$ \\
\bottomrule
\end{tabular}%
}
\end{table}

\paragraph{Parallel layouts and device comparisons.}
OLMoE vocabulary checksums agreed at 8,192 positions on A100 and H100, and packed routes matched across 131,072 token--layer pairs. Two A100s gave matching integer accumulators and exponents across 288 row, 24 column and 24 expert layouts. On eight development positions native RTX cache versus A100 teacher disagreed on 44/128 ordered routes and the reverse on 36/128. Both differed on 8/8 log probabilities.
\begin{table}[!htbp]
\centering
\caption{\textbf{OLMoE-0125-DPO disagreements.} Here w denotes raw vocabulary words and fp.\ denotes fingerprints.}
\label{tab:scope}
\footnotesize
\setlength{\tabcolsep}{3.0pt}
\resizebox{.58\linewidth}{!}{%
\begin{tabular}{@{}lrrr@{}}
\toprule
Paths Compared & Logp Diffs & Route Diffs & Full-Vocab Check \\
\midrule
RTX BF16 (dev subset) & $8/8$ & $36/128$ & $373{,}487/402{,}432$ w \\
RTX ref.\ (cache/teach.) & $\mathbf{0/32}$ & $\mathbf{0/512}$ & $\mathbf{0/1{,}609{,}728}$ w \\
RTX cache / A100 teach. & $\mathbf{0/32}$ & $\mathbf{0/512}$ & $\mathbf{0/32}$ SHA-256 \\
A100 cache / RTX teach. & $\mathbf{0/32}$ & $\mathbf{0/512}$ & $\mathbf{0/32}$ SHA-256 \\
Online \texttt{A5} (3 seeds) & $\mathbf{0/4.87\text{M}}$ & $\mathbf{0/4.87\text{M}}$ & $\mathbf{0/4.87\text{M}}$ fp. \\
\bottomrule
\end{tabular}%
}
\end{table}
\clearpage
\section{Kernel Microbenchmarks and A100 Decode Ablation}
\label{app:systems}

Table~\ref{tab:app_sys} separates a teacher-shaped projection on the RTX 4090 from autoregressive decoding on an A100-SXM4-80GB. The native BF16 timing applies only to the projection. The A100 experiment compares two versions of the same Ozaki reference. It includes no native BF16 decode baseline.

\begin{table}[!htbp]
\centering
\caption{\textbf{Separate benchmarks by device.} (a) One projection with $M=3{,}192$, $K=N=2{,}048$. Wins count faster candidate calls in seven interleaved repetitions. (b) Three timing pairs at a 320-token cap using the same 16 prompts and eight answers per prompt. Each run generated the same 15,676 valid tokens.}
\label{tab:app_sys}
\small
\begin{tabular*}{\linewidth}{@{\extracolsep{\fill}}lrrr@{}}
\toprule
\multicolumn{4}{@{}l}{\textbf{(a) RTX 4090 projection}}\\
Candidate (control) & Candidate (ms) & Control (ms) & Wins\\
\midrule
1 packed vendor call (6 calls) & 1.602 & 1.878 & 7/7\\
6-product output tile (packed) & 0.492 & 1.661 & 7/7\\
Joint pack (tile fusion) & 0.458 & 0.502 & 6/7\\
Prepacked tile fusion & 0.438 & --- & ---\\
5-product algebraic (6-product) & 0.530 & 0.429 & 0/7\\
Native BF16 in the same session & 0.285 & --- & ---\\
\bottomrule
\end{tabular*}

\medskip
\begin{tabular*}{\linewidth}{@{\extracolsep{\fill}}lrrr@{}}
\toprule
\multicolumn{4}{@{}l}{\textbf{(b) A100 reference decode, 320-token cap}}\\
Pair & Original, 1/16 cached (s) & Revised, 16/16 cached (s) & Original / revised\\
\midrule
1 & 223.47 & 15.97 & $13.99\times$\\
2 & 224.66 & 15.57 & $14.43\times$\\
3 & 220.66 & 15.58 & $14.16\times$\\
\bottomrule
\end{tabular*}
\end{table}

\paragraph{Projection.}
Writing all six INT32 planes would move 156.9 MB in output alone. Output-tile fusion avoids that intermediate materialization. A five-product alternative lost all seven timing pairs. A different route to high-precision emulation uses modular reconstruction \citep{ozaki2025schemeii}.

\paragraph{Decode.}
The clock starts after the synchronized prefill forward pass and stops when generation returns, before reward scoring. At the 320-token cap the original integer key--value cache budget covered only one layer, with 4,785 uncached layer accesses per run. The revision cached all 16, compacted active rows and fused the selected log-probability calculation. Peak allocated memory rose from 29.65 to 33.87 GiB. In a separate untimed generation, all 788,565,504 BF16 vocabulary words agreed.

\begin{figure}[!htbp]
  \centering
  \includegraphics[width=\textwidth]{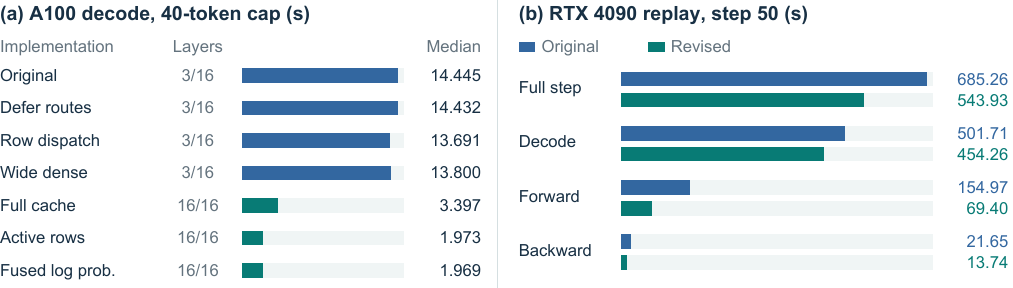}
  \caption{\textbf{Decode and full-step timing have different boundaries.} (a) The 40-token variants ran in two opposite orders. The layer count shows coverage of the integer cache. (b) A separate RTX 4090 replay from step 50 through weight writeback and cache invalidation. Forward and backward took $55.2\%$ and $36.6\%$ less time. All 80 gradient digests matched. A separate seven-pair test reduced median BF16 writeback time from 7.98 to 2.58 ms ($67.7\%$).}
\label{fig:systems}
\end{figure}

The median of the three original-to-revised time ratios is $14.16\times$ (median time reduction $92.94\%$). Dividing the two marginal medians, 223.47 and 15.58 seconds, gives $14.34\times$. We compute both summaries before rounding. The three pairs repeat one workload. At the shorter 40-token cap the original budget covered \emph{three} layers. Increasing coverage to 16 alone reduced median decode time by $76.5\%$ there (Figure~\ref{fig:systems}a).

\clearpage
\section{Per-Seed Online Diagnostics and Registered Rules}
\label{app:online}

The registered nine-run baseline uses a two-sided 90\% Welch interval with three runs per arm. Improvement requires an estimate of at least $+2$ pp with a strictly positive lower limit. Equivalence requires the entire interval to lie inside $(-2,+2)$ pp and the A7 detached control to lose at least two points with its upper limit below zero. Neither criterion is satisfied.

For A0 detached the mean absolute same-version log-probability gaps by seed were $0.01265$, $0.01422$ and $0.01246$ nats. For A7 detached the corresponding means were $0.06548$, $0.06429$ and $0.06535$ nats, including the sampling perturbation. The A5 comparison gave zero selected log-probability differences in 4,868,433 valid positions.
\begin{table}[!htbp]
\centering
\caption{\textbf{The 15 online runs.} Each seed column gives the number correct out of 1,319 GSM8K items. Entropy is the seed mean over steps 90--99 in nats. Mismatch is the pooled fraction of valid positions with $|\delta|>\log(1.01)$ computed in FP64 from stored FP32 values. Step GPU-hours sum the three runs in each row. In A7 logged, the recorded probability conditions on the sampled noise.}
\label{tab:endpoints}
\footnotesize
\setlength{\tabcolsep}{4.0pt}
\resizebox{\textwidth}{!}{%
\begin{tabular}{@{}llrrrrrcc@{}}
\toprule
Arm (Execution) & Denominator & Seed 1 & Seed 2 & Seed 3 & Mean Acc. & $H_{90\text{--}99}$ & $|\delta|>\ln(1.01)$ & Step GPU-h \\
\midrule
\texttt{A0\_det} (Native BF16) & trainer ($r\equiv 1$) & $963\,(73.01\%)$ & $957\,(72.55\%)$ & $940\,(71.27\%)$ & $72.28\%$ & $0.214$ & $17.9\%$ & $4.61$ \\
\texttt{A0\_log} (Native BF16) & sampler ($\ell_s$) & $944\,(71.57\%)$ & $904\,(68.54\%)$ & $910\,(68.99\%)$ & $69.70\%$ & $0.196$ & $17.0\%$ & $5.59$ \\
\texttt{A5} (Ozaki Reference) & trainer ($r\equiv 1$) & $950\,(72.02\%)$ & $943\,(71.49\%)$ & $940\,(71.27\%)$ & $71.59\%$ & $0.216$ & $0.0\%$ & $26.52$ \\
\texttt{A7\_det} (Noisy $\sigma{=}0.5$) & trainer ($r\equiv 1$) & $970\,(73.54\%)$ & $955\,(72.40\%)$ & $933\,(70.74\%)$ & $72.23\%$ & $0.211$ & $31.6\%$ & $4.60$ \\
\texttt{A7\_log} (Noisy $\sigma{=}0.5$) & sampler (cond.) & $904\,(68.54\%)$ & $915\,(69.37\%)$ & $945\,(71.65\%)$ & $69.85\%$ & $0.270$ & $33.5\%$ & $5.93$ \\
\bottomrule
\end{tabular}%
}
\end{table}

\paragraph{Two clocks and a nonconcurrent control.}
Step GPU-hours sum elapsed time within the 100 individual training steps on one A100 per run, excluding evaluations and time between steps. The initial nine runs used RunPod Serverless (Python 3.12.16). The six logged runs used RunPod Pods (Python 3.12.3). Both reported A100-SXM4-80GB and PyTorch 2.9.1+cu128. The source revision also changed. Logged step totals exceeded detached totals by $21.15\%$ in A0 and $28.75\%$ in A7, using unrounded times.

Repeating A0 detached seed 2 with the later code and entropy recording preserved all 100 rollout digests and weight fingerprints and all 1,319 correctness indicators. Summed step time rose from 5,213.45 to 6,708.71 s ($+28.68\%$). A separate clock from stage start to the final step's bookkeeping marker rose from 5,533.90 to 7,002.79 s ($+26.54\%$). This interval includes intervening work such as the midpoint evaluation and ends before final evaluation. Neither contrast isolates Python, host scheduling or denominator overhead.

\paragraph{Endpoint reconstruction.}
For each seed we sum the archived per-item binary correctness indicators and divide by 1,319. The three per-arm accuracies in percentage points define sample means and variances. For the preregistered A5 and A0 detached comparison, put $a=s_5^2/3$ and $b=s_0^2/3$. The unpaired standard error is $\sqrt{a+b}=0.56847$ pp. The Welch--Satterthwaite degrees of freedom are $(a+b)^2/(a^2/2+b^2/2)=2.71555$. Using the two-sided 90\% critical value gives $[-2.0793,+0.7146]$ pp. Despite shared seeds the registered calculation omits any pairing covariance. An unpaired standard error need not capture dependence within a seed. For the interaction, use the sample standard deviation of the three within-seed contrasts in \S\ref{sec:campaign}. A separate exploratory paired comparison of A5 with A0 logged gives $+1.90$ pp, 90\% CI $[-0.28,+4.08]$, $p=0.126$.

\section{Entropy Strata, Coefficient Changes and Routing Replay}
\label{app:mech}
\paragraph{Bounding entropy from one probability.}
Let $p$ be the trainer probability of the sampled action, $V=50{,}304$, and $h_2(p)=-p\log p-(1-p)\log(1-p)$ in nats. Splitting off this action in the entropy chain rule gives $H=h_2(p)+(1-p)H_{\rm rest}$. Since the conditional remainder has at most $V-1$ possible outcomes,
\begin{equation}
 h_2(p)\le H \le h_2(p)+(1-p)\log(V-1).
 \label{eq:hbound}
\end{equation}
The upper bound below 0.10 nats certifies low entropy and the lower bound above 0.50 certifies high entropy. The resulting groups need not be quartiles. This check classifies 72.7--76.1\% of positions in the archived mismatch runs. The historical bound check recorded no violations in 3,621,888 checks. Table~\ref{tab:app_bounds} reports relative high-to-low mass on logged trajectories. Its last two columns instead use the total-mass decomposition in Eq.~\ref{eq:shapley}.

\begin{figure}[!htbp]
  \centering
  \includegraphics[width=\textwidth]{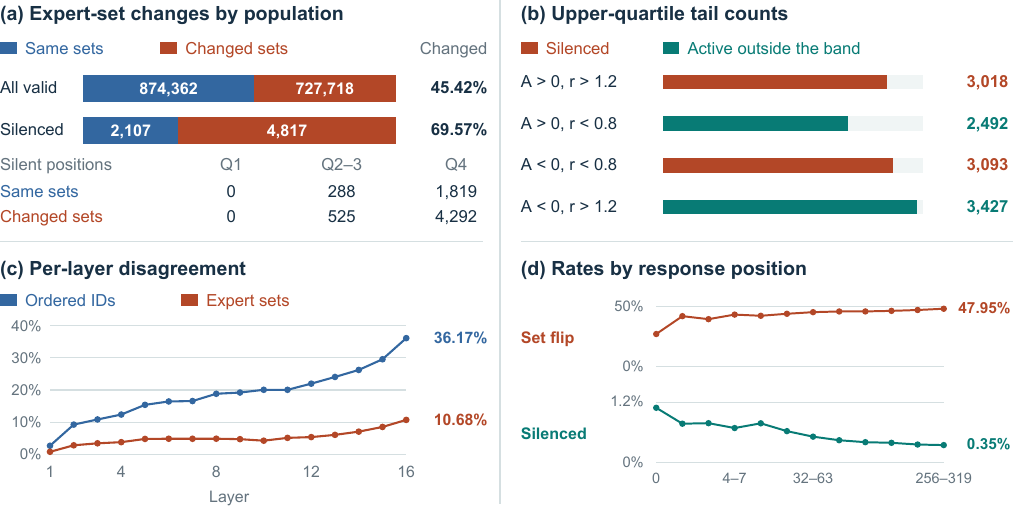}
  \caption{\textbf{Expert sets, entropy and silencing.} (a,b) A0 detached seed 2 repeat, with logged ratios reconstructed offline. Changed sets in at least one layer account for $45.42\%$ of 1,602,080 valid positions and $69.57\%$ of 6,924 silent positions. The other $30.43\%$ of silent positions match all sets. The cells and tail bars count positions. Table~\ref{tab:app_2x2} reports weighted mass. (c,d) A0 logged, with equal seed weights. Set flips rise from $0.73\%$ to $10.68\%$ between layers 1 and 16. We divide route changes by all valid positions and silencing by valid positions with nonzero advantage. Panel (d) plots bins at equal spacing on separate scales. Bins start at indices 0, 1, 2, 4, 8, 16, 32, 64, 96, 128, 192 and 256. The last ends at 319.}
  \label{fig:mechanistic}
\end{figure}

\begin{table}[!htbp]
\centering
\caption{\textbf{Full-vocabulary entropy in the A0 detached seed 2 repeat.} We form strata within each batch over all valid tokens. Across 100 batches the mean cutoffs were 0.0003, 0.331 and 0.826 nats. The first part compares logged ratios without and with PPO clipping, relative to detached mass. The second splits the Q4 change by the location of the ratio. Each sign's detached mass is normalized separately. The last column reports unweighted log-ratio moments.}
\label{tab:app_2x2}
\footnotesize
\setlength{\tabcolsep}{4pt}
\resizebox{\linewidth}{!}{%
\begin{tabular}{@{}lrrrrr@{}}
\toprule
Exact Entropy Stratum (Mean Batch Cutoff) & Share of Silenced & $A>0$ Mass $\Delta$ (ratio / +clip) & $A<0$ Mass $\Delta$ (ratio / +clip) & Pos/Neg $\Delta$ & Steps Down \\
\midrule
Low-H (Q1, mean batch cutoff $\le 0.0003$) & $0.00\%$ ($0$) & $+0.000\%$ / $+0.000\%$ & $+0.000\%$ / $+0.000\%$ & $+0.000\%$ & --- \\
Mid-H (Q2--Q3) & $11.74\%$ ($813$) & $+0.003\%$ / $-0.158\%$ & $-0.011\%$ / $-0.158\%$ & $-0.000\%$ & --- \\
High-H (Q4, mean batch cutoff $\ge 0.331$) & $\mathbf{88.26\%}$ ($6{,}111$) & $+0.024\%$ / $\mathbf{-3.165\%}$ & $+0.016\%$ / $\mathbf{-1.655\%}$ & $\mathbf{-1.536\%}$ & $95/100$ \\
Top-10\% H (mean batch cutoff $\ge 0.826$) & $\mathbf{49.61\%}$ ($3{,}435$) & $-0.049\%$ / $\mathbf{-4.361\%}$ & $+0.007\%$ / $\mathbf{-2.304\%}$ & $\mathbf{-2.106\%}$ & $86/100$ \\
\midrule
\multicolumn{6}{@{}l}{\textbf{High-H (Q4) Exact Three-Part Decomposition vs.\ Detached ($r\equiv 1$) Baseline}} \\
Sign (Clipped $n$, Mean $r$ / $|A|N^{-1}$-wt) & Clipped Tail & Unclipped Opp.\ Tail & In-Band $[0.8, 1.2]$ & Total $\Delta$ & Unweighted $\bar{\delta}\;(\sigma_\delta)$ \\
\midrule
$A>0$ ($3{,}018$, $1.3551$ / $1.3565$) & $-2.3511\%$ & $-0.5745\%$ ($r<0.8$) & $-0.2398\%$ & $\mathbf{-3.1654\%}$ & $-0.0042\;(0.0925)$ \\
$A<0$ ($3{,}093$, $0.6934$ / $0.6894$) & $-2.4233\%$ & $\mathbf{+1.0109\%}$ ($r>1.2$) & $-0.2426\%$ & $\mathbf{-1.6550\%}$ & $-0.0052\;(0.1051)$ \\
\bottomrule
\end{tabular}%
}
\end{table}

\begin{table}[!htbp]
\centering
\caption{\textbf{Routing replay by A0 logged trajectory.} The current, prefix and batch target columns count remaining silent positions among originally silent positions with no current set flip. The final column also accounts for newly silent positions in the whole population. Across all 5,103,103 positions the net reduction is 14,268. See Appendix~\ref{app:layout} for off-mask checks.}
\label{tab:app_replay}
\footnotesize
\setlength{\tabcolsep}{3.8pt}
\resizebox{\linewidth}{!}{%
\begin{tabular}{@{}lrrrrrrr@{}}
\toprule
Trajectory & Valid Tok. & Orig.\ Sil. & Target 0-Flip & Cur.-Only Rem. & Prefix-Iso.\ Rem. & Batch-Wide Targ.\ Rem. & Batch-Wide Pop.\ (Surv.+New=Total) \\
\midrule
\texttt{A0-s1} & $1{,}734{,}484$ & $5{,}761$ & $1{,}720$ & $1{,}720\,(100\%)$ & $108\,(6.28\%)$ & $133\,(7.73\%)$ & $230 + 391 = 621$ \\
\texttt{A0-s2} & $1{,}663{,}539$ & $5{,}028$ & $1{,}527$ & $1{,}527\,(100\%)$ & $103\,(6.75\%)$ & $92\,(6.02\%)$ & $191 + 316 = 507$ \\
\texttt{A0-s3} & $1{,}705{,}080$ & $5{,}122$ & $1{,}494$ & $1{,}494\,(100\%)$ & $98\,(6.56\%)$ & $87\,(5.82\%)$ & $189 + 326 = 515$ \\
\midrule
\textbf{Total} & $\mathbf{5{,}103{,}103}$ & $\mathbf{15{,}911}$ & $\mathbf{4{,}741\,(29.80\%)}$ & $\mathbf{4{,}741\,(100\%)}$ & $\mathbf{309\,(6.52\%)}$ & $\mathbf{312\,(6.58\%)}$ & $\mathbf{610 + 1{,}033 = 1{,}643\,(10.33\%)}$ \\
\bottomrule
\end{tabular}%
}
\end{table}

\begin{table}[!htbp]
\centering
\caption{\textbf{Certified entropy strata across the logged runs.} The high-to-low mass ratio decreases in every logged batch. Comparing positive and negative mass within the certified high group gives a decrease in 549/600 native and 600/600 noisy batches when detached trajectories are included.}
\label{tab:app_bounds}
\footnotesize
\setlength{\tabcolsep}{4.5pt}
\begin{tabular}{@{}lrrrrrr@{}}
\toprule
Logged Run & Classified Tok. & High/Low (Ratio Only) & High/Low (+PPO Clip) & Steps $\downarrow$ & $C_{\text{rule}}$ (pp) & $C_{\text{traj}}$ (pp) \\
\midrule
\texttt{A0-s1-logged} & $74.91\%$ & $+0.048\%$ & $-1.362\%$ & $100/100$ & $-0.520$ & $+0.073$ \\
\texttt{A0-s2-logged} & $75.77\%$ & $+0.114\%$ & $-1.340\%$ & $100/100$ & $-0.565$ & $-9.007$ \\
\texttt{A0-s3-logged} & $76.15\%$ & $+0.134\%$ & $-1.277\%$ & $100/100$ & $-0.497$ & $-4.312$ \\
\texttt{A7-s1-logged} & $73.55\%$ & $+1.400\%$ & $-20.030\%$ & $100/100$ & $-5.334$ & $-0.363$ \\
\texttt{A7-s2-logged} & $72.68\%$ & $+1.436\%$ & $-20.065\%$ & $100/100$ & $-5.600$ & $+8.661$ \\
\texttt{A7-s3-logged} & $73.36\%$ & $+1.537\%$ & $-20.064\%$ & $100/100$ & $-5.496$ & $+5.247$ \\
\bottomrule
\end{tabular}
\end{table}

\paragraph{Position and token identity.}
For the three A0 logged seeds, consider positions 0, 1--15, 64--95 and 256--319. Averaging the seed rates equally within each bin gives set-flip rates of $27.02\%$, $41.98\%$, $45.69\%$ and $47.95\%$ over valid positions. Silencing rates among valid positions with nonzero advantage are $1.09\%$, $0.75\%$, $0.44\%$ and $0.35\%$ (a $68\%$ drop from first to last). In the separate A0 detached seed 2 repeat, position 0 has mean entropy 1.036 nats.
The 15,911 silent positions in the logged runs span 3,186 distinct token IDs. The most frequent 10, 25 and 100 IDs account for $15.0\%$, $27.1\%$ and $48.9\%$ of silence. Current-position replay leaves 7,613 ($47.85\%$) silent.

\clearpage
\section{Item-Level Outcomes and Single-Router Probes}
\label{app:forensics}
\begin{figure}[!htbp]
  \centering
  \includegraphics[width=\textwidth]{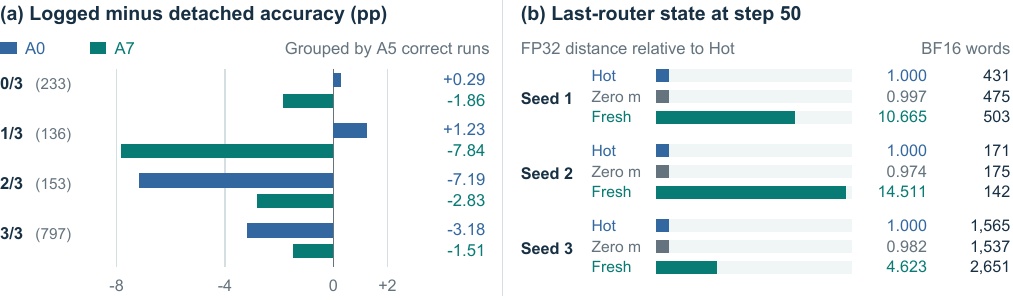}
  \caption{\textbf{Item outcomes and a separate optimizer sensitivity test.} (a) Mean logged-minus-detached accuracy by number of A5 runs solving each item. Parentheses give item counts. (b) Final-router master distance relative to Hot within each seed. The last column counts unequal BF16 words. Hot and Zero $m$ use update 51. Fresh clears both moments and uses update 1. In seed 2 a larger master distance accompanies fewer unequal BF16 words.}
  \label{fig:forensics}
\end{figure}

\subsection{Item comparisons by A5 consensus}
\label{sec:forensics}
Stratifying all $1{,}319$ GSM8K items by \texttt{A5} 3-seed consensus ($0/3$: $233$, $1/3$: $136$, $2/3$: $153$, $3/3$: $797$) defines strata without using the A0 outcomes (Figure~\ref{fig:forensics}a).
Summed 3-seed \texttt{A0\_log}$-$\texttt{A0\_det} item differences are $+2$ ($+0.29$\,pp on $0/3$), $+5$ ($+1.23$\,pp on $1/3$), $-33$ ($-7.19$\,pp, $-11.0$\,q/seed on $2/3$), and $-76$ ($\mathbf{-3.18\text{ pp}}$, $\mathbf{-25.3\text{ q/seed}}$ on the $3/3$ stratum), placing $76/102{=}\mathbf{74.5\%}$ of the net drop ($-34.0$\,q/seed) and $76/109{=}69.7\%$ of losing-tier gross loss in the $3/3$ tier.
For seeds 1, 2 and 3, the sets correct under A0 detached but wrong under A0 logged contain 93, 139 and 125 items. Two independent uniform subsets of sizes $a,b$ from 1,319 items have expected intersection $ab/1319$ by linearity of expectation. The pairs $(1,2),(1,3),(2,3)$ have intersections 31, 18 and 59 compared with expectations 9.80, 8.81 and 13.17. Eight items are common to all three, compared with 0.93 under the same independence model. These are descriptive references. Item difficulty creates dependence.

For comparison, the mean number of correctness changes over the three seed pairs within each arm ranges from 183.3 to 192.7 for A0 and A5 and from 222.0 to 235.3 for A7. Individual pairs range from 168 to 204 and 195 to 245, respectively.
\begin{table}[!htbp]
\centering
\caption{\textbf{Item comparisons and a separate router probe.} Left, changes in pp and in mean correct items per seed between the logged and detached runs. Right, step-50 last-router distances (131,072 parameters) with unequal BF16 word counts in parentheses.}
\label{tab:app_forensics}
\footnotesize
\setlength{\tabcolsep}{3.8pt}
\resizebox{\linewidth}{!}{%
\begin{tabular}{@{}lrrr@{\hspace{12pt}}lrrrr@{}}
\toprule
\multicolumn{4}{@{}l}{\textbf{Items grouped by A5 consensus}} & \multicolumn{5}{@{}l}{\textbf{Step-50 AdamW sensitivity (FP32 $L_2$ / BF16 Flips)}} \\
A5 Tier ($n$) & \texttt{A0} $\Delta$pp ($\Delta$q/s) & \texttt{A7} $\Delta$pp ($\Delta$q/s) & Net Share & Seed & Hot $L_2$ (w) & Zero-$m$/Hot & Fresh/Hot & Fresh (w) \\
\midrule
$0/3$ ($233$) & $+0.29$ ($+0.7$) & $-1.86$ ($-4.3$) & $-2.0\%$ & s1 & $2.04{\times}10^{-5}$ ($431$) & $0.997$ & $10.67\times$ & $503$ \\
$1/3$ ($136$) & $+1.23$ ($+1.7$) & $-7.84$ ($-10.7$) & $-4.9\%$ & s2 & $7.39{\times}10^{-6}$ ($171$) & $0.974$ & $\mathbf{14.51\times}$ & $\mathbf{142}$ \\
$2/3$ ($153$) & $-7.19$ ($-11.0$) & $-2.83$ ($-4.3$) & $32.4\%$ & s3 & $1.04{\times}10^{-4}$ ($1{,}565$) & $0.982$ & $4.62\times$ & $2{,}651$ \\
$3/3$ ($797$) & $\mathbf{-3.18}$ ($\mathbf{-25.3}$) & $-1.51$ ($-12.0$) & $\mathbf{74.5\%}$ & \multicolumn{5}{@{}l}{Mean over seed pairs: \texttt{A0\_det} $183.3$, \texttt{A0\_log} $188.0$, \texttt{A5} $192.7$, \texttt{A7} $222$--$235$ q.} \\
\bottomrule
\end{tabular}%
}
\end{table}

\paragraph{Paired step-0 final-router updates (64 valid tokens, $131{,}072$ router weights).}
For seed~1 (pilot), $\|\Delta g\|/\|g\|=2.834\%$, $10{,}461$ FP32 / $56$ BF16 weight diffs, $0/4$ changed held-out prefixes.
For seed~2 (locked), $\|\Delta g\|/\|g\|=25.477\%$, $19{,}304$ FP32 / $488$ BF16 weight diffs, $1/4$ changed prefixes ($\mathrm{TV}=0.03097$, top-1 $50.68\%\to 47.84\%$, rank preserved).
For seed~3 (locked), $\|\Delta g\|/\|g\|=0.152\%$, $10{,}448$ FP32 / $52$ BF16 weight diffs, $0/4$ changed prefixes.

\clearpage
\section{Auxiliary Studies on Blinded KV Overwrite, Reward Proxy, Continuation, and Zero-Advantage Skip}
\label{app:aux}

\begin{figure}[!htbp]
  \centering
  \includegraphics[width=\textwidth]{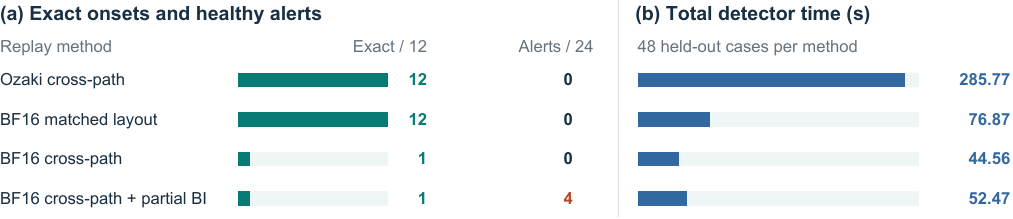}
  \caption{\textbf{Blinded key--value overwrite localization on an A100.} (a) Exact onset hits among the 12 material faults and alerts among 24 healthy cases. Partial BI uses selected batch-invariant kernels. (b) Synchronized detector time over all 48 held-out cases, including both reference and candidate forwards. The two cross-path BF16 checks each found one material onset despite lower total time.}
  \label{fig:app_kv_blind}
\end{figure}

\paragraph{Blinded KV-overwrite localization (A100, 24 held-out pairs; Figure~\ref{fig:app_kv_blind}).}
Thresholds were calibrated on 16 healthy groups ($0.31639$\,nats cross-path BF16; $0$ matched-layout BF16; $0.24067$\,nats cross-path BF16 + partial batch-invariant kernels; any FP32 diff for Ozaki).
Of 24 injected contiguous KV overwrites, 12 exceeded the prespecified $5\%$ frozen gradient-change threshold.
Dividing total detector time by exact material hits yields 23.81 s for cross-path Ozaki, 6.41 s for matched-layout BF16, 44.56 s for cross-path BF16 and 52.47 s with partial BI. This summary depends on detection success. Cross-path Ozaki took 285.77 s in total versus 44.56 s for cross-path BF16. The first alarm positions were sealed before unblinding.

\paragraph{Preference-model proxy.}
Scoring a single 16-question ($25{,}559$-token) batch once with frozen \texttt{Skywork-Reward-V2-\allowbreak Qwen3-0.6B} ($R$) and comparing against $R-\beta\sum_t(\ell_{\text{rollout},t}-\ell_{\text{ref},t})$ produced $0, 1, 1, 3$ strict pairwise order-flips out of $448$ pairs at $\beta=0.02, 0.05, 0.10, 0.20$ with zero top-choice changes.

\paragraph{Fixed-budget response continuation and zero-advantage backward skip.}
Concealing suffixes past token~192 across all $115{,}200$ historical responses ($98{,}998$ finished peers, baseline MAE $0.054045$ against cap-320 advantages): at one slot per eligible step ($893/900$ batches), potential impact $I_j=\sum_{i\in F}|a_i(k+1)-a_i(k)|$ removed $15.89\%$ error (completed-peer count $14.39\%$, last-number match + count $21.34\%$ in $33{,}051$ tokens, prefix-informed probability $\times I_j$ $22.14\%$ in $38{,}713$ tokens).
Under a strict equal-token chronological budget ($23{,}040$ suffix tokens across 9 runs), last-number match + count removed $11.70\%$ vs.\ $9.99\%$ for probability $\times I_j$ and $3.64\%$ for count alone (matching prefixes required median $15$ extra tokens vs.\ $105$ for nonmatches).
Separately, skipping backward passes on $6$ zero-advantage groups ($5{,}252$ tokens) in a frozen 16-question replay while preserving forward checks and full denominator $N$ cut replay time from $101.81\to 73.86$\,s with exact gradient and optimizer-state agreement ($39.6\%$ of \texttt{A5} groups, $1{,}901/4{,}800$, had zero advantage).

\section{Proposed Controls and Reproducibility}
\label{app:pending}

\paragraph{Proposed seven-way comparison after 50 updates.}
A proposed study would start from the archived \texttt{A7-s1} step-50 checkpoint. Seven paired branches would share identical 80-tensor master weights, BF16 shadows, $(m_{50},v_{50},t{=}50)$, microbatches, advantages, and masks, crossing three denominators---native unnoised BF16 sampler probability, realized noise-conditional probability, and antithetic-pair $(\pm\eta)$ FP64 estimate of the noise-marginal probability---with PPO clipping ON/OFF plus the detached anchor ($r\equiv 1$), evaluating Hot/Zero-$m$/Fresh AdamW states, final-layer expert gradients (read-only), and held-out total variation, alongside a native \texttt{A0-s1} control. A pair of opposite noise draws would provide a Monte Carlo estimate, with sampling error, distinct from the probability conditional on the noise used to generate the action.

\paragraph{Proposed four-way A100 benchmark.}
Interleaved same-card A100 comparisons of original BF16, rescheduled BF16, original Ozaki (1/16 KV), and optimized Ozaki (\texttt{active\_rows\_cache\_logp}) would align decode and full-step throughput on one denominator alongside post-writeback cache-invalidation full-vocabulary checks.

\paragraph{Reproducibility statement.}
We retained training logs, per-step records and replay summaries. The analyses use different units of observation (Appendix~\ref{app:forks}). For the six-branch experiment, only summary statistics, hashes and local loss coefficients were retained. The full per-coordinate gradients cannot be recovered from these records.

\clearpage
\section{Expert Grouping at Fixed Causal-Prefix Routes}
\label{app:layout}

\paragraph{Isolation checks.}
In the 300-batch replay, 5,699,060 valid off-mask comparison positions agreed bitwise on selected FP32 log probabilities and full-vocabulary BF16 logits. A further 10,981,714 off-mask route comparisons included padding. These are counts of comparisons across interventions, not unique generation positions. The three seed contributions to the 273 scope disagreements were 111, 93 and 69. Only 98 of all 4,741 targets had identical selected log-probability words between the two replay scopes. The 571 order-matched cases included 43 positions still silent after prefix replay.

\paragraph{Directional checks.}
For each of the four step-zero disagreements we also tested a distinct active-in-both control, selected from the same batch and, where available, the same question. In each direction we first ran the zero-placeholder intervention with the recipient layout unchanged. All 16 controls reproduced the recipient. The complete exchange includes both peer placeholders and the focal response's rows after the prediction position, including padding. The onset-layer intervention instead replaces only the unweighted expert outputs at the first differing layer of the focal prefix.

Each comparison was performed on an A100-SXM4-80GB. For every target we differentiated the original loss with respect to its selected trainer log probability and checked the result against the signed threshold, with the sampler probability, advantage and full-batch denominator fixed.
\begin{table}[!htbp]
\centering
\caption{\textbf{Changing the layout of peer responses can reverse PPO silencing.} Counts refer to four discordant cases tested in both directions. We count a change when the direct loss derivative switches between zero and nonzero. Exact matches compare the intervention with the opposite scope. The final column requires bitwise agreement at all $325$ recorded points across the focal prefix.}
\label{tab:layout_cross}
\small
\begin{tabular*}{\linewidth}{@{\extracolsep{\fill}}lrrr@{}}
\toprule
Intervention & Decisions changed & Log-probability matches & Full trace matches \\
\midrule
Original layout & $0/8$ & $0/8$ & $0/8$ \\
Later positions only & $0/8$ & $0/8$ & $0/8$ \\
Peer responses only & $8/8$ & $7/8$ & $6/8$ \\
Complete layout exchange & $8/8$ & $8/8$ & $8/8$ \\
Onset layer only & $4/8$ & $0/8$ & $0/8$ \\
\bottomrule
\end{tabular*}
\end{table}

\paragraph{Decision versus numerical agreement.}
Only the complete exchange reproduced every opposite trace and all 50,304 target logits in both directions for all eight cases including controls. In Case D, $B$ receiving only the peers of $S$ yields $0.999677$ instead of $1.000222$. Both ratios are active. In one control, changing only later placeholders changed the ratio from $1.053719$ to $1.000046$ without changing its decision. In the discordant cases, exchanging only the first differing layer's unweighted outputs reverses both directions for A and D and neither for B and C.
\begin{table}[!htbp]
\centering
\caption{\textbf{Paired probability ratios in the four step-zero disagreements.} $S[B]$ denotes isolated replay using only the peer assignments of the full batch, and $B[S]$ the reverse. Bold ratios silence the direct derivative ($r>1.2$ for $A>0$, $r<0.8$ for $A<0$). The last two columns give the layers where discrepancies began in the prefix and at the target, respectively (one-based).}
\label{tab:layout_cases}
\small
\begin{tabular*}{\linewidth}{@{\extracolsep{\fill}}lccrrrrcc@{}}
\toprule
Case (question) & Seed & Sign & $S$ & $B$ & $S[B]$ & $B[S]$ & Expert layer & Attention layer \\
\midrule
A (6615) & 1 & $+$ & 1.086858 & \textbf{1.240729} & \textbf{1.240729} & 1.086858 & 7 & 8 \\
B (928) & 2 & $-$ & \textbf{0.792483} & 1.001024 & 1.001024 & \textbf{0.792483} & 1 & 2 \\
C (6078) & 3 & $+$ & \textbf{1.272172} & 1.129638 & 1.129638 & \textbf{1.272172} & 10 & 11 \\
D (2429) & 3 & $+$ & 1.000222 & \textbf{1.270501} & \textbf{1.270501} & 0.999677 & 2 & 3 \\
\bottomrule
\end{tabular*}
\end{table}

The first discrepancies in the four cases occurred at 11, 9, 6 and 4 earlier positions, respectively. At this layer, expert inputs, gate weights and ordered IDs still agreed. The first target discrepancy in the next layer's attention is an observed trace location. There was no separate test of the necessity of that operation. The peer intervention changes both the number of rows and their positions within expert groups.

\clearpage
\section{Additional paired checks on the archived training states}
\label{app:forks}
\subsection{Direct derivatives in the upper entropy quartile}
For each recorded trajectory we compare the two losses on the same 100 inputs. The per-batch 75th percentile includes all valid positions. We sum the absolute derivative mass for each sign, then divide by its own detached mass. The reduction ratio is the positive loss divided by the negative loss.
\begin{table}[ht]
\centering\small
\caption{\textbf{Same-batch denominator substitution.} The source identifies the trajectory on which both losses are evaluated. The last column counts batches where the positive-to-negative mass ratio decreased.}
\label{tab:q4audit}
\begin{tabular}{@{}lrrrrr@{}}
\toprule
Source & Q4 positions & Positive & Negative & Reduction ratio & Batches\\
\midrule
A0 detached & 1,262,662 & $-2.7040\%$ & $-1.3809\%$ & 1.9581 & 285/300\\
A0 logged   & 1,275,931 & $-2.4111\%$ & $-1.2380\%$ & 1.9475 & 281/300\\
A7 detached & 1,269,009 & $-25.4915\%$ & $-14.0503\%$ & 1.8143 & 300/300\\
A7 logged   & 1,300,000 & $-27.0533\%$ & $-14.9835\%$ & 1.8055 & 300/300\\
\bottomrule
\end{tabular}
\end{table}

\paragraph{Scope of agreement.}
All twelve trajectory totals have the same direction. The 34 opposite batches come from native runs. Six pairs share their first batch. Trainer log probabilities, route summaries and forward fingerprints matched for 1,200 batches. Complete optimizer-state checks agreed at 22 of 24 checkpoints. A7 logged seed 1 showed FP32 differences despite matching BF16 copies.
\paragraph{Limits of replay verification.}
The FP32 exceptions affect the tenth layer's query projection. After 50 updates, three master words, ten first-moment words and eleven second-moment words differed. After 100 updates, three master and nine second-moment words differed. For the six logged runs a separate CPU check matched all 600 old-log-probability digests and all 600 signed silence counts. None of the 600 complete FP32 ratio digests matched. The offline coefficient analysis uses the saved log probabilities and explicitly recomputed ratios. Aggregate agreement cannot certify every original ratio word or the membership of every historical mask. The four-case intervention and the pilot instead retain direct derivative checks.

\subsection{All trainable tensors at twelve recorded states}
\begin{table}[ht]
\centering\small
\caption{\textbf{Single-update branches at A0 detached states.} For each batch we retain the forward pass, rewards, token masks, advantages, microbatch order, initial weights and optimizer state. Gradient comparisons precede global norm clipping. Each branch then applies its own clipping and an AdamW step. Distances between the resulting FP32 master weights and between the rounded BF16 copies are shown in units of $10^{-3}$. Angles compare the two gradient or displacement vectors.}
\label{tab:forks}
\begin{tabular}{@{}rrrrrrrr@{}}
\toprule
 & & \multicolumn{2}{c}{Gradient} & \multicolumn{2}{c}{FP32 displacement} & \multicolumn{2}{c}{BF16 writeback}\\
\cmidrule(lr){3-4}\cmidrule(lr){5-6}\cmidrule(lr){7-8}
Seed & Step & Rel.\ gap (\%) & Angle ($^\circ$) & Distance & Angle ($^\circ$) & Distance & Unequal words\\
\midrule
\tableinput sections/forks.tex 
\bottomrule
\end{tabular}
\end{table}

The relative gap is $\|g_{\rm log}-g_{\rm det}\|_2/\|g_{\rm det}\|_2$. The detached update was verified at all twelve states. For seed 1 from steps 25 to 75, FP32 distance and the number of unequal BF16 words both fell in all 16 layers. BF16 distance rose in 15 layers. Across 36 pairs of noninitial states, FP32 and BF16 distances reverse order in 12. The count of unequal BF16 words disagrees with the FP32 ordering once and the BF16 ordering thirteen times. These pairs share observations.

\clearpage
\section{Tail Substitutions and Distributional Counterexamples}
\label{app:thresholds}
For the same 100-batch A0 detached seed 2 repeat, let $G$ denote the Gaussian fit in \S\ref{sec:signals} and $\Delta X=X-X_G$. With the notation of Eq.~\ref{eq:tails},
\[
 F-F_G=(\Delta M_+-\Delta M_-)-\Delta U_++\Delta L_- .
\]
Assume the negative active mass is positive in each reported ratio. If $F_G>0$, substituting the measured upper integral alone reverses its sign precisely when $\Delta U_+>F_G$. Substituting the lower integral alone reverses it precisely when $-\Delta L_->F_G$. These statements follow by holding the three remaining terms fixed. The condition for the full change is $\Delta U_+-\Delta L_->F_G+\Delta M_+-\Delta M_-$. Only differences in $F$ add this way. The percentages in Table~\ref{tab:replace} have different denominators.

\begin{table}[ht]
\centering
\caption{\textbf{Which replacement changes the sign?} Entries give $D_{\rm PN}$ in percent. The middle columns replace one integral at a time. Percentage ratios do not add. The last two rows reuse the same part of the same trajectory as diagnostic cases.}
\label{tab:replace}
\small
\begin{tabular}{@{}llrrrr@{}}
\toprule
Steps & Rule & Gaussian & Upper only & Lower only & Empirical\\
\midrule
0--99 & PPO & $-1.4691$ & $-1.5202$ & $-1.5002$ & $-1.5358$\\
0--99 & LOG12 & $+0.9654$ & $+0.9131$ & $\mathbf{-0.5641}$ & $-0.5999$\\
0--99 & LOG125 & $+0.5995$ & $\mathbf{-0.3824}$ & $+0.5678$ & $-0.3981$\\
\midrule
20--29 & LOG12 & $+2.7252$ & $+1.7308$ & $+0.5039$ & $-0.4778$\\
20--29 & LOG125 & $+1.2878$ & $+0.1161$ & $+0.7455$ & $-0.4287$\\
\bottomrule
\end{tabular}
\end{table}
Both individual substitutions fail in steps 20--29 of this same technical repeat. In steps 50--59, even the empirical LOG12 sign changes to $+0.0360\%$. These blocks were inspected after the full-run results.

\paragraph{Can a single standardized distance predict the switch?}
Exponential weighting of a Gaussian shifts its centre from $\mu$ to $\mu+\sigma^2$. At the lower LOG12 and upper LOG125 thresholds, distances from this centre in their respective standard deviations are $1.742$ and $2.289$. For steps 20--29 they are $1.700$ and $2.637$. The weighted kurtoses in that block are $79.60$ and $19.96$ (negative and positive groups). Consider the conjecture that a lower distance below $1.98$ and an upper distance above $1.98$ suffice to predict the two individual sign reversals. These numbers satisfy both conditions in both windows, yet neither single substitution flips the sign in the shorter window. This descriptive counterexample also works for any fixed cutoff strictly between 1.742 and 2.289. It does not test a separately estimated distribution-specific crossing.

\paragraph{A continuous counterexample.}
Use the same zero-centred mixture for both signs, with weights $0.99,0.01$ and variances $0.0001,0.9901$. Each Gaussian component has negative density derivative for $x>0$ and positive derivative for $x<0$, so the mixture is symmetric and unimodal. If $v_i$ and $p_i$ denote the component variances and mixture probabilities, then
\[
 E[X^2]=\sum_i p_i v_i=0.01,\qquad
 \frac{E[X^4]}{E[X^2]^2}=\frac{3\sum_i p_i v_i^2}{(\sum_i p_i v_i)^2}\approx294.09 .
\] The standardized distances for its matched Gaussian are $1.923$ and $2.131$. For each component of variance $s^2$, the positive upper integral is $e^{s^2/2}\Phi((s^2-\log u)/s)$, with $\Phi$ the standard normal CDF. At $u=1.25$ the mixture gives $1.279\%$, below the matched Gaussian's $1.661\%$. High kurtosis alone does not imply an excess at this threshold.

\clearpage
\section{Can Question-Level Accumulation Alone Explain the Residual?}
\label{app:accumulation}
$D,P,S,R$ here denote the four gradient branches in \S\ref{sec:updates}. Let $g_{bi}$ denote the gradient contribution of question $i$ in branch $b\in\{D,P,S,R\}$. Suppose the four exact sums satisfy $G_D+G_P=G_S+G_R$ and the only errors are FP32 additions in reduction trees of maximum depth $h$. Under rounding to nearest without overflow or inexact underflow, put $u_{32}=2^{-24}$ and $\gamma_h=hu_{32}/(1-hu_{32})$ for $hu_{32}<1$. Then
\[
 \|\eta\|_2\leq\gamma_h\sum_b\sum_i\|g_{bi}\|_2 .
\]
Indeed each leaf is multiplied by a coordinatewise product of at most $h$ factors $1+\delta$, $|\delta|\le u_{32}$. Its relative perturbation is bounded by $\gamma_h$. Apply the triangle inequality within and then across branches. To save one scalar per question one can store an upper bound on $\max_b\|g_{bi}\|_2$ and multiply the sum by four. A small $\gamma_h$ alone cannot exclude large cancellation.

For the 16-question pilot, assume sequential FP32 accumulation of BF16 question gradients. Write $p_{bj}$ for the stored partial sum through question $j$. The first term is exact. With $n=16$, the triangle inequality gives
\[
 \max_{b,\,2\le j<n}\|p_{bj}\|_2\ge
 \frac{\|\eta\|_2/u_{32}-\sum_b\|p_{bn}\|_2}{4(n-2)}
 \ \geq\ 2186.87 .
\]
This necessary condition is directly testable in a future trace. The original partial sums were not retained.

\paragraph{How the bound is evaluated.}
For round-to-nearest FP32, the absolute error at a normal rounded output is bounded by half the larger adjacent spacing, hence by $u_{32}$ times the magnitude of that output. Sequential sums of BF16 leaves lie on the $2^{-133}$ lattice, so subnormal sums are exact under gradual underflow. Summing the vector inequalities gives $\norm\eta\le u_{32}\sum_b\sum_{j=2}^{n}\norm{p_{bj}}$. Removing the four terminal norms leaves $4(n-2)$ interior terms. The bound uses $\norm{\eta}\ge0.00729962352$ and $\sum_b\norm{p_{bn}}\le2.549$ from the retained norm audit.

\paragraph{Why endpoints cannot locate the first discrepancy.}
At the first coordinate of each of 80 tensors, two synthetic sets of 16 BF16 leaves reproduce the same four archived FP32 endpoints in sequential accumulation. One construction puts the residual into the leaves and adds them exactly. The other uses opposite branch permutations per question and exploits absorption and cancellation in the reduction. Seventy-nine of these coordinates have nonzero residuals. The examples are arithmetic constructions. Their realizability by the model is unknown.

\paragraph{A separate CPU check.}
We use the first question, answer slot 6, with 59 prompt tokens and seven answer tokens to score eight positions. Only response index 4 has the switched zero coefficient. For each of the two backward edges, 16 heads, 66 key positions and 128 channels over four branches give 540,672 recorded values. Decoding BF16 inputs as integers in units of $2^{-133}$ permits exact product sums. Table~\ref{tab:cpu} separates a failure of superposition within a simulated arithmetic rule from a failure to match recorded CPU words.

\begin{table}[htbp]
\centering\small
\caption{\textbf{Last-layer key and value gradients in the short CPU prefix.} Non-additivity counts compare the four real-valued outputs coordinatewise, using exact arithmetic on the represented numbers. The last two columns compare individual simulated outputs with recorded BF16 values.}
\label{tab:cpu}
\begin{tabular}{@{}lrrrr@{}}
\toprule
&\multicolumn{2}{c}{Non-additive coordinates}&\multicolumn{2}{c}{Unequal output words}\\
\cmidrule(lr){2-3}\cmidrule(lr){4-5}
Arithmetic & Key & Value & Key & Value\\
\midrule
Exact products and sum & 0 & 0 & --- & ---\\
Exact sum rounded to BF16 & 84,393 & 84,080 & 13 & 18\\
Exact sum rounded to FP32 then BF16 & 84,391 & 84,083 & 10 & 12\\
Sequential FP32, before writeback & 41,847 & 42,852 & --- & ---\\
Sequential FP32 then BF16 & 84,391 & 84,084 & 0 & 0\\
Reversed FP32 then BF16 & 84,391 & 84,084 & 18 & 15\\
\bottomrule
\end{tabular}
\end{table}
Both orders give the same counts of non-additive coordinates after BF16 conversion despite differing output words. In the forward-order arithmetic reconstruction the first four terms preserve the identity. Adding the fifth, where the permutation changes, gives nonzero residuals at 34,836 key and 35,727 value coordinates. Intermediate sums here are simulated. We observed only the inputs and outputs of those edges.

\paragraph{Scope of formal checks.}
We used Lean to verify 14 conditional results in real algebra and real inner-product spaces. They cover the two-tail criterion, substitution identities, projection identities and the common-linear-map error bound. The proofs take the integrals and vectors as inputs. They do not formalize the measure-theoretic symmetry argument, automatic differentiation, hardware execution or the experimental data.

\end{document}